\documentclass[preprint,12pt]{elsarticle}

\usepackage{amsmath,amsfonts,amssymb}
\usepackage{textcomp}

\usepackage{algorithm}
\usepackage{algpseudocode}

\usepackage{array}
\usepackage{booktabs}
\usepackage{graphicx}
\usepackage{makecell}
\usepackage{multirow}
\usepackage{threeparttable}
\usepackage{tablefootnote}
\usepackage{stfloats}
\usepackage{verbatim}
\usepackage[hyphens]{url}

\usepackage{tikz}
\usepackage{pgfplots}
\usepackage{pgfplotstable}
\pgfplotsset{compat=1.18}

\usepackage[colorlinks=true,breaklinks=true]{hyperref}

\providecommand{\GN}{\operatorname{GN}}
\providecommand{\LN}{\operatorname{LN}}
\providecommand{\GELU}{\operatorname{GELU}}
\providecommand{\GAP}{\operatorname{GAP}}
\providecommand{\GMP}{\operatorname{GMP}}
\providecommand{\Drop}{\operatorname{Drop}}
\providecommand{\Up}{\operatorname{Up}}
\providecommand{\AvgPool}{\operatorname{AvgPool}}
\providecommand{\Concat}{\operatorname{Concat}}
\providecommand{\softmax}{\operatorname{softmax}}

\biboptions{numbers,sort&compress}

\journal{Biomedical Signal Processing and Control}

\begin{document}
\begin{frontmatter}

\title{DermCBPF-Net: Multiscale Cross-Backbone Feature Fusion for Skin Lesion Classification}

\author[inst1]{Rabin Dulal}
\ead{rabin.dulal@sydneymet.edu.au}

\address[inst1]{Sydney Metropolitan Institute of Technology, Sydney, NSW, Australia}

\begin{abstract}
Accurate multiclass skin lesion classification remains challenging because visually similar conditions exhibit overlapping colour, texture, and morphological characteristics. Although convolutional neural networks (CNNs), Vision Transformers (ViTs), and Mamba-based architectures offer complementary representation capabilities, effectively integrating their heterogeneous features across spatial resolutions remains challenging. This study benchmarks 24 CNN, Transformer, and Mamba architectures on a balanced dataset of 39 skin lesion classes. Based on validation performance, ConvNeXtV2-L, ViT-L/16, and VMamba are selected as representative backbones. Building on this analysis, we propose DermCBPF-Net, a dual-backbone classification framework featuring a Cross-Backbone Pyramid Fusion (CBPF) module. CBPF aligns hierarchical convolutional features with spatially reconstructed Transformer patch tokens at three resolutions, integrating them through lateral fusion, channel projection, and top-down semantic refinement. Dual global average and max pooling aggregate the refined multi-scale features, which are combined with the original global representations of both backbones. Across five independent runs, DermCBPF-Net achieves 95.82\% mean test accuracy, outperforming the strongest of twelve independently implemented comparison methods by 3.54 percentage points. Controlled comparisons further demonstrate improvements of 2.87--5.14 percentage points over alternative feature-fusion strategies and 3.95 percentage points over prediction-level ensembling. Component-level ablations, cross-architecture pairings, and loss-function comparisons further examine the proposed design. A reduced-scale configuration achieves 92.58\% accuracy with 97.891 million parameters and 18.41 GFLOPs, approximately 19\% of the full model's parameter count and computational cost. These findings demonstrate the effectiveness of cross-backbone multi-scale feature integration for multiclass skin lesion classification.
\end{abstract}


\end{frontmatter}

\section{Introduction}
Skin diseases encompass a broad range of conditions with diverse clinical appearances, levels of severity, and patterns of progression~\cite{allugunti2022machine}. Accurate classification is important for supporting timely diagnosis and appropriate treatment. However, distinguishing between skin conditions can be difficult because different diseases may exhibit similar colours, textures, and morphological characteristics. Their visual appearance can also vary with skin tone, lesion characteristics, and image acquisition conditions~\cite{hameed2018multi,rathod2018diagnosis,hanum2026attention}. Although clinical examination and laboratory procedures such as biopsy provide important diagnostic information, these processes can be time-consuming and require specialised expertise. Consequently, automated image-based classification has attracted increasing attention as a potential tool to assist skin disease assessment.

Early automated skin lesion classification methods commonly relied on handcrafted image descriptors, including colour, texture, shape, and boundary information, followed by conventional machine learning classifiers such as support vector machines, decision trees, and random forests~\cite{ahammed2022machine}. The performance of these methods depended substantially on the selected descriptors and preprocessing procedures, which often required domain-specific knowledge~\cite{dulal2026deep}. Deep learning has provided an alternative by learning hierarchical representations directly from image data. In particular, convolutional neural networks (CNNs) have been widely applied to skin image analysis because their convolutional operations can capture local visual patterns, including lesion boundaries, texture variations, colour distributions, and morphological details~\cite{sazzadul2023deep}. Nevertheless, the local and hierarchical nature of convolutional feature extraction can make the modelling of relationships between spatially distant image regions challenging.

Vision Transformers (ViTs)~\cite{dosovitskiy2020image} provide a different approach to visual representation learning. By applying self-attention to image patches, they can model relationships across spatially separated regions and capture global contextual information. Transformer-based methods have consequently been investigated for skin lesion classification~\cite{krishna2025lesionaid}. However, a conventional ViT represents an image as a sequence of patch tokens rather than producing the hierarchical feature maps commonly available from multi-stage CNNs. This difference in feature representation creates a practical challenge when combining the two architectures: CNN feature maps are naturally available at multiple spatial resolutions, whereas the patch representations of a conventional ViT are initially formed at a single spatial resolution. More recently, Mamba-based architectures have also been explored for visual representation learning. Based on selective state-space models, they offer an alternative mechanism for modelling long-range dependencies with computational complexity that scales approximately linearly with sequence length~\cite{gu2023mamba}. Their application to skin lesion analysis has been investigated in recent studies~\cite{yao2025dermamamba,zhang2025skinmamba}. These architectural developments provide different approaches to extracting local, hierarchical, and contextual information, making their comparative evaluation relevant to the design of skin lesion classification systems.

Hybrid CNN--ViT methods have sought to combine convolutional feature extraction with Transformer-based contextual modelling. Existing studies have explored different approaches to combining these representations, including feature fusion and dual-architecture designs~\cite{pacal2025novel,aruk2025novel,melon2026dual}. However, the integration of heterogeneous feature representations raises several design questions that are not resolved simply by combining two backbones. In particular, a hierarchical CNN provides feature maps at different spatial resolutions, while a conventional ViT provides patch-token representations at a fixed resolution. Aligning these representations across multiple spatial scales requires decisions about spatial correspondence, channel compatibility, and the propagation of information between resolutions. Furthermore, a fusion operation may combine features without necessarily preserving the contributions of both the multi-scale representations and the original global backbone embeddings. These considerations motivate a more structured investigation of cross-backbone feature integration.

Three related research questions therefore motivate this study. First, how can hierarchical CNN feature maps and ViT patch-token representations be aligned and integrated at corresponding spatial resolutions? Second, does a structured multi-scale fusion design provide an advantage over alternative feature-fusion operations when the backbones, classification head, data splits, and training protocol are held constant? Third, does the effectiveness of the fusion framework depend on the architectural families selected for combination? Although feature addition, concatenation, attention-based fusion, and feature pyramid designs have been investigated in deep learning, their comparative effects can be difficult to establish when other architectural and training choices also vary. A controlled evaluation is therefore necessary to examine the contribution of the fusion mechanism itself.

To investigate these questions, this study proposes DermCBPF-Net, a dual-backbone skin lesion classifier based on ConvNeXtV2-L and ViT-L/16. The two backbones are selected following a benchmark of 24 CNN, Transformer, and Mamba architectures under a common experimental protocol. The proposed Cross-Backbone Pyramid Fusion (CBPF) module is a specific adaptation of the lateral and top-down organisation used in feature pyramid networks to the heterogeneous representations produced by the selected backbones. It aligns the hierarchical feature maps from ConvNeXtV2-L with spatially reconstructed ViT patch-token representations at three resolutions. At each level, the paired features are normalised, concatenated, and projected into a common channel space. A top-down pathway then propagates higher-level semantic information across the pyramid, with convolutional refinement at the corresponding scales. The resulting multi-scale representations are summarised using global average and maximum pooling. These descriptors are combined with the original global representations from both backbones before classification. This design enables the classifier to use both the refined cross-backbone pyramid features and the global information retained by the individual feature extractors.

The main contributions of this study are as follows:

\begin{itemize}
    \item A cross-backbone multi-scale fusion framework is developed for integrating heterogeneous CNN and ViT representations. The proposed CBPF module aligns ConvNeXtV2-L stage feature maps with spatially reconstructed ViT patch-token representations at three resolutions. It combines lateral feature integration with top-down refinement and retains the original global representations of both backbones for the final classification stage.

    \item A controlled comparison of feature-integration strategies is conducted using the same ConvNeXtV2-L and ViT-L/16 backbones, classification head, data splits, and training protocol. CBPF is evaluated against element-wise addition, feature concatenation, a conventional feature pyramid network (FPN), Multi-Head Attention Feature Fusion (MHAFF), and prediction-level ensembling. Component-level validation ablations further examine the contributions of the lateral fusion, top-down pathway, smoothing convolutions, pooling strategy, pyramid levels, and global backbone representations.

    \item A comparative benchmark of 24 CNN, Transformer, and Mamba architectures is conducted to guide backbone selection. The three pairwise combinations of ConvNeXtV2-L, ViT-L/16, and VMamba are also evaluated using the CBPF framework to examine how the choice of architectural pair affects classification performance.

    \item The proposed model is evaluated against twelve recent methods that are independently implemented and trained under the study protocol. The assessment includes five independent runs, class-wise prediction analysis, qualitative Grad-CAM visualisations, and a reduced-scale configuration to examine the accuracy and computational-cost trade-off.
\end{itemize}

Across five independent runs, DermCBPF-Net achieves a mean test accuracy of 95.82\%, exceeding the strongest comparison method by 3.54 percentage points under the evaluated protocol. In the controlled fusion experiments, CBPF also achieves higher accuracy than the alternative feature-fusion strategies and prediction-level ensemble. A reduced-scale configuration obtains 92.58\% test accuracy using 97.891 million parameters and 18.41 GFLOPs, approximately 19\% of the full model's parameter count and computational cost. These results provide empirical evidence for the proposed fusion design on the evaluated dataset and predefined split. They should not, however, be interpreted as evidence of generalisation to external clinical settings, which requires independent evaluation.

The remainder of this paper is organised as follows. Section~\ref{rw} reviews existing approaches to deep learning-based skin lesion classification. Section~\ref{method} describes the dataset, evaluated architectures, proposed DermCBPF-Net, and experimental setup. Section~\ref{rnd} presents the experimental results, including backbone selection, comparisons with recent methods, fusion strategies, backbone pairings, loss functions, confusion matrix analysis, Grad-CAM visualisations, and the reduced-scale configuration. Section~\ref{abl} reports the component-level ablation study, and Section~\ref{conclusion} concludes the paper.

\section{Related Works}
\label{rw}
This section reviews existing deep learning approaches for skin lesion classification, focusing on three major architectural categories: convolutional neural networks (CNNs), Transformer-based models, and Mamba-based architectures. It discusses their underlying mechanisms, applications to skin lesion analysis, and limitations, highlighting recent developments that motivate further research into effective and robust classification methods.

\textbf{Convolutional neural networks (CNNs)} have been widely adopted for skin lesion classification because of their ability to learn hierarchical visual representations directly from images. Through successive convolutional and pooling operations, CNNs extract discriminative features ranging from low-level patterns, such as edges and textures, to higher-level representations of lesion morphology and structure. Their effectiveness in skin lesion classification has been investigated in numerous studies~\cite{arora2023comparative,young2019deep,srinivasu2021classification,kassem2020skin,rafay2023efficientskindis,sadik2023depth,gouda2022detection,vieira2025deep}. Several established CNN architectures have been explored for this task, including ResNet~\cite{he2016deep}, Inception-ResNet~\cite{szegedy2017inception}, EfficientNet~\cite{tan2019efficientnet}, Xception~\cite{chollet2017xception}, GoogLeNet~\cite{szegedy2015going}, DenseNet~\cite{huang2017densely}, MobileNet~\cite{howard2017mobilenets}, ConvNeXt~\cite{woo2023convnext}, and VGG~\cite{simonyan2014very}. These architectures incorporate different design principles to improve feature reuse, information propagation, multiscale representation learning, and computational efficiency. Lightweight CNNs, such as MobileNet, are particularly relevant to resource-constrained applications, whereas deeper architectures aim to learn more expressive visual representations. Despite these advantages, conventional CNNs primarily rely on local receptive fields and may require additional mechanisms to effectively capture long-range dependencies and global relationships between spatially distant lesion regions. These limitations have encouraged the exploration of attention-based and alternative sequence-modelling architectures that can complement local feature extraction with broader contextual reasoning.

\textbf{Transformer}-based architectures have emerged as an important alternative to conventional CNNs because of their ability to model relationships between spatially separated image regions through self-attention. By representing images as sequences of patches or hierarchical visual tokens, Transformers can capture global contextual information that may be useful for distinguishing lesions with similar local characteristics but different overall structures. Vision Transformer (ViT)-based approaches and hierarchical architectures such as the Swin Transformer~\cite{liu2021swin} have consequently attracted attention in skin lesion classification. Existing studies have investigated Transformer-based methods for multiclass classification and computationally efficient lesion analysis~\cite{ayas2023multiclass,desale2024efficient,hanum2026attention}. More specifically, attention-guided learning~\cite{hanum2026attention} explores the use of attention mechanisms to emphasise diagnostically relevant image features, while DermViT~\cite{zhang2025dermvit} applies a Transformer-based architecture to skin lesion analysis. However, the effectiveness of conventional Transformer models can be constrained by their computational demands and dependence on sufficient training data, particularly when annotated medical images are limited. Furthermore, global attention alone does not necessarily guarantee effective preservation of fine-grained textural and morphological details. To address these challenges, hybrid architectures combine the complementary strengths of CNNs and Transformers. For example, recent hybrid CNN-ViT approaches~\cite{pacal2025novel,aruk2025novel} seek to integrate the local feature extraction capabilities of convolutional operations with the global contextual modelling of self-attention. Such combinations offer a potential means of capturing both subtle lesion-specific details and broader structural relationships.

More recently, \textbf{Mamba}-based architectures have gained attention in computer vision and medical image analysis because they provide an alternative mechanism for modelling long-range dependencies without relying on conventional self-attention. Based on selective state-space models, Mamba processes sequential representations by dynamically controlling how information is retained and propagated. Vision-oriented adaptations, including VMamba~\cite{liu2024vmamba} and MambaVision~\cite{hatamizadeh2025mambavision}, provide architectural foundations for applying state-space modelling to visual recognition tasks. These models aim to combine broad contextual modelling with computationally efficient processing, making them promising candidates for medical image analysis~\cite{liu2025vision}. In skin lesion classification, DermaMamba~\cite{yao2025dermamamba} and SkinMamba~\cite{zhang2025skinmamba} investigate the application of state-space modelling to learn discriminative lesion representations. Nevertheless, adapting Mamba-based architectures to medical images presents challenges, including preserving fine-grained spatial information, capturing subtle lesion boundaries and textural variations, and learning robust representations from relatively limited annotated datasets. Consequently, further investigation is required to determine how effectively state-space models can integrate local visual details with long-range contextual information for reliable skin lesion classification.

Beyond these principal architectural categories, recent studies have explored complementary \textbf{hybrid} strategies involving feature fusion, attention mechanisms, ensemble learning, explainability, and efficient network design. DermaFusionNet (DFN)~\cite{melon2026dual} investigates feature fusion to combine complementary representations, whereas attention-guided approaches~\cite{hanum2026attention} focus on identifying informative image regions. EFAM-Net~\cite{ji2024efam} explores feature aggregation and attention mechanisms, while SKINC-NET~\cite{asif2025skinc} introduces a deep learning framework for skin lesion classification. Other studies have considered deep ensemble learning~\cite{thwin2024skin}, explainable learning mechanisms~\cite{hosny2024explainable}, and lightweight architectures such as S-MobileNet~\cite{sulthana2024novel}. MOAT~\cite{radhakrishnan2025moat} further investigates alternative architectural designs for visual representation learning. Collectively, these approaches reflect a broader effort to improve the discriminative capability, interpretability, and computational efficiency of skin lesion classification systems. However, differences in architectural design, feature extraction strategies, and learning mechanisms make it important to assess these methods under consistent experimental conditions. In particular, the effective integration of local lesion characteristics, global contextual information, and computationally efficient representation learning remains an important research direction. These considerations motivate the investigation of architectures that can improve classification performance on defined skin lesion datasets. Whether such improvements generalise across institutions, patient populations, imaging devices, and acquisition settings requires separate external validation.

Existing approaches provide limited exploration of multi-scale fusion between hierarchical CNN features and global ViT representations, while the effectiveness of alternative fusion strategies remains insufficiently investigated under controlled settings. To address these gaps, our Cross-Backbone Pyramid Fusion (CBPF) integrates complementary local and global representations at multiple spatial scales, preserving fine-grained lesion details while incorporating broader contextual information. This design provides a testable way to combine these representations; its empirical benefit is assessed through controlled comparisons on the dataset used in this study.

\section{Methodology}
\label{method}

This section describes the dataset, evaluated architectures, proposed DermCBPF-Net, and experimental setup.

\subsection{Dataset Description}
We used the publicly available 39-class skin lesion dataset prepared by Hanum et al.~\cite{hanum2026attention} without modification. The dataset was curated from five public sources and contains both clinical and dermoscopic images. Each class was capped at 130 images by the dataset authors and divided into training, validation, and test subsets, giving 90 training images and 20 validation images per class, and 20 test images per class (780 in total). We retained this predefined split in all experiments. According to the dataset authors, the split was performed before augmentation, so augmentation was confined to the training data; no additional augmentation was applied in this study. To our knowledge, this is the only publicly available benchmark with this 39-class label set.

\subsection{Evaluated Deep Learning Architectures}

We evaluated representative CNN-based, Transformer-based, and Mamba-based architectures. These models were selected based on the reviewed literature. Their parameter counts and computational costs (GFLOPs) are reported in Table~\ref{base_model}. Additional architectures were included to provide a broader comparison of model performance.

\subsection{Proposed Method}
\label{sec:method}

\subsubsection{Overview}
\label{subsec:overview}

Let
$\mathcal{D}=\{(\mathbf{x}_n,y_n)\}_{n=1}^{N}$
denote the labelled skin lesion dataset. Each image is represented by
$\mathbf{x}_n\in\mathbb{R}^{3\times H\times W}$, where
$H=W=224$. The class label is
$y_n\in\{1,\ldots,K\}$, where $K=39$.

The proposed DermCBPF-Net maps an input image to a probability vector over the $K$ classes. It uses two feature extractors: ConvNeXtV2-L~\cite{woo2023convnext} and ViT-L/16~\cite{dosovitskiy2020image}. They extract complementary spatial and contextual features from the same image.

The proposed Cross-Backbone Pyramid Fusion (CBPF) framework combines these features at three spatial scales. It uses lateral feature fusion and a top-down pathway. The resulting pyramid descriptor is combined with the global feature representations. A single classification head then predicts the skin lesion class. All trainable components are fine-tuned end to end.

Table~\ref{tab:config} presents the layer-wise configuration. Algorithm~\ref{alg:forward} summarises the forward pass. The source code is available at:
\url{https://github.com/ratom/DermCBPFNet}.

\begin{figure*}[!t]
\centering
\includegraphics[width=\textwidth]{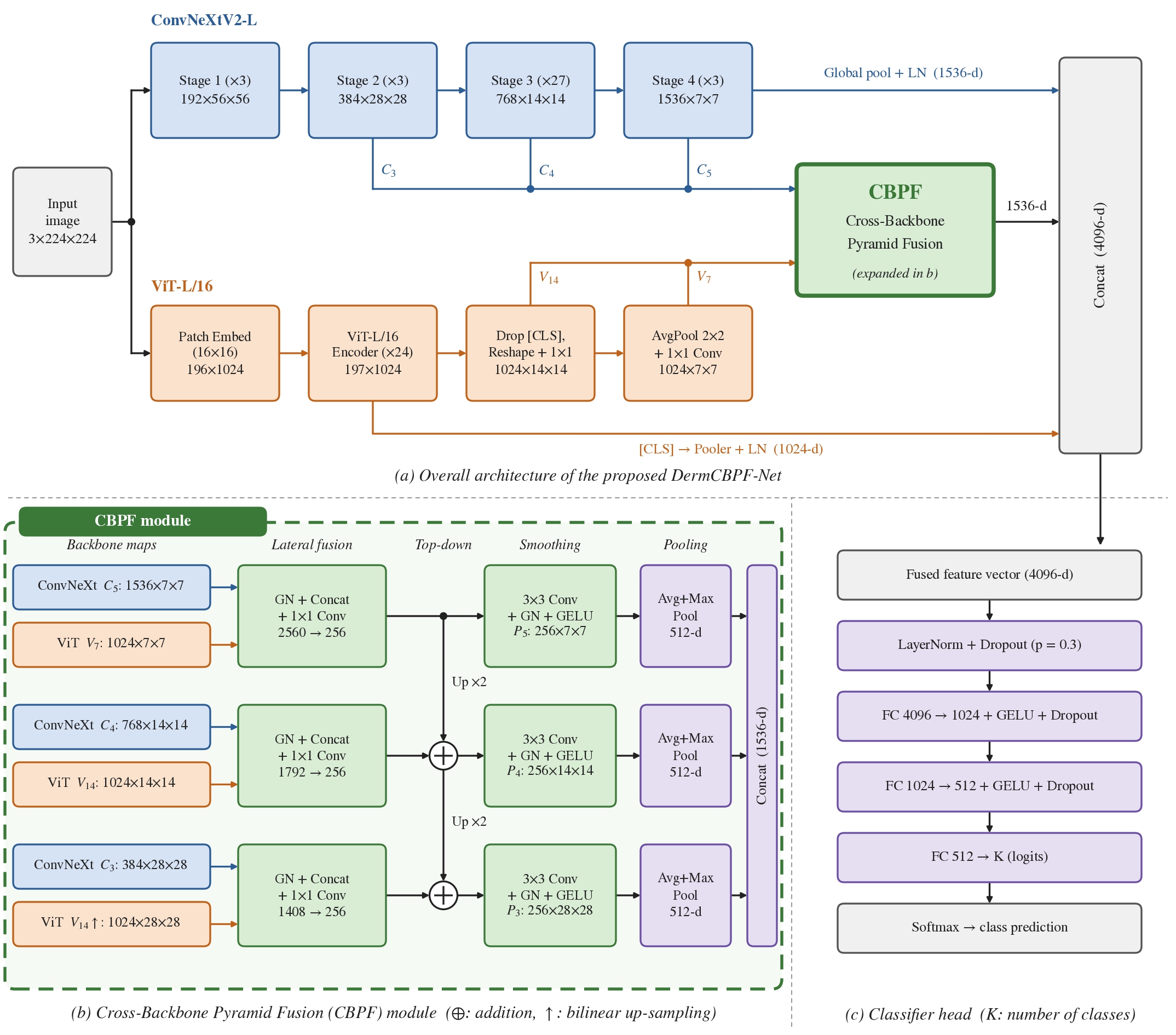}
\caption{Architecture of DermCBPF-Net. ConvNeXtV2-L and ViT-L/16 extract features from the input image. The proposed CBPF framework fuses these features at three spatial scales. The resulting pyramid descriptor is combined with the global feature representations and passed to a single classification head. (a) Overall architecture. (b) CBPF module ($\oplus$: element-wise addition). (c) Classification head.}
\label{fig:arch}
\end{figure*}

\subsubsection{Feature Extraction}
\label{subsec:backbones}

\paragraph{Convolutional Feature Extraction}

ConvNeXtV2-L~\cite{woo2023convnext} begins with a $4\times4$ convolution with stride 4. It contains four stages with $(3,3,27,3)$ blocks and channel widths of $(192,384,768,1536)$. Each block uses a $7\times7$ depth-wise convolution, layer normalisation, a point-wise MLP, GELU activation, and global response normalisation.

Let $\mathcal{E}_C(\cdot)$ denote the ConvNeXtV2-L encoder. The outputs of its last three stages are used as multi-scale feature maps:

\begin{equation}
(\mathbf{C}_3,\mathbf{C}_4,\mathbf{C}_5)
=\mathcal{E}_C(\mathbf{x}),
\qquad
\mathbf{C}_l\in\mathbb{R}^{c_l\times h_l\times h_l},
\label{eq:convmaps}
\end{equation}

where
$(c_3,c_4,c_5)=(384,768,1536)$ and
$(h_3,h_4,h_5)=(28,14,7)$.

The global feature representation is obtained by applying global average pooling (GAP) to the final feature map, followed by the encoder's final normalisation layer:

\begin{equation}
\mathbf{g}_C=
\LN_0\big(\GAP(\mathbf{C}_5)\big)
\in\mathbb{R}^{1536},
\label{eq:gC}
\end{equation}

where

\begin{equation}
\GAP(\mathbf{X})=
\frac{1}{hw}
\sum_{i=1}^{h}\sum_{j=1}^{w}
\mathbf{X}_{:,i,j}.
\end{equation}

Layer normalisation~\cite{ba2016ln} is defined as

\begin{equation}
\LN(\mathbf{u})=
\boldsymbol{\gamma}\odot
\frac{\mathbf{u}-\mu(\mathbf{u})\mathbf{1}}
{\sqrt{\sigma^2(\mathbf{u})+\varepsilon}}
+\boldsymbol{\beta},
\label{eq:ln}
\end{equation}

where $\mu(\mathbf{u})$ and $\sigma^2(\mathbf{u})$ are the mean and variance of the input vector. The learnable parameters are
$\boldsymbol{\gamma},\boldsymbol{\beta}\in\mathbb{R}^{m}$.
The value of $\varepsilon$ is $10^{-5}$. Each layer normalisation operation has its own parameters. $\LN_0$ denotes the final normalisation layer of ConvNeXtV2-L.

\paragraph{Transformer Feature Extraction}

ViT-L/16~\cite{dosovitskiy2020image} divides the $224\times224$ image into 196 non-overlapping patches of size $16\times16$. Each patch is projected into a 1024-dimensional embedding. A learnable [CLS] token and positional embeddings are added. The resulting 197 tokens are processed by 24 Transformer encoder layers with 16 attention heads.

Let

\begin{equation}
\mathcal{E}_V(\mathbf{x})
=(\mathbf{h}_{\mathrm{cls}},\mathbf{T}),
\end{equation}

where $\mathbf{h}_{\mathrm{cls}}\in\mathbb{R}^{D}$ is the [CLS] token and
$\mathbf{T}\in\mathbb{R}^{196\times D}$ contains the patch tokens.
Here, $D=1024$.

The global feature representation is obtained using the ViT pooler, which applies a dense layer followed by a hyperbolic tangent activation:

\begin{equation}
\mathbf{g}_V=
\tanh\big(
\mathbf{W}_p\mathbf{h}_{\mathrm{cls}}+\mathbf{b}_p
\big)
\in\mathbb{R}^{D}.
\label{eq:gV}
\end{equation}

To obtain spatial feature maps for fusion, the patch tokens are reshaped into a two-dimensional grid:

\begin{equation}
\mathbf{F}=\mathcal{R}(\mathbf{T})
\in\mathbb{R}^{D\times14\times14},
\end{equation}

where

\begin{equation}
\mathbf{F}_{:,i,j}=\mathbf{t}_{14i+j},
\qquad i,j\in\{0,\ldots,13\}.
\end{equation}

Two feature maps are then generated at different resolutions:

\begin{align}
\mathbf{V}_{14}&=\phi_0(\mathbf{F})
\in\mathbb{R}^{D\times14\times14},
\label{eq:V14}\\
\mathbf{V}_{7}&=
\phi_1\big(
\AvgPool_{2\times2}(\mathbf{F})
\big)
\in\mathbb{R}^{D\times7\times7},
\label{eq:V7}
\end{align}

where $\AvgPool_{2\times2}$ denotes average pooling with a $2\times2$ kernel and stride 2. The function $\phi_0$ is a learnable $1\times1$ convolution applied to the $14\times14$ map, while $\phi_1$ is a learnable $1\times1$ convolution applied after average pooling. Both retain 1024 channels. The resulting Transformer maps provide $14\times14$ and $7\times7$ representations. For the finest pyramid level, the $14\times14$ representation is bilinearly upsampled to $28\times28$; no additional ViT encoder stage is introduced.

\subsubsection{Cross-Backbone Pyramid Fusion (CBPF)}
\label{subsec:cbpf}

\paragraph{Design rationale}

The two encoders generate fundamentally different feature representations. ConvNeXtV2-L produces hierarchical spatial feature maps that preserve multi-level visual information, whereas ViT-L/16 generates a sequence of patch embeddings alongside a global [CLS] representation. To exploit the complementary characteristics of these architectures, the proposed CBPF module establishes a unified multi-scale representation through a structured cross-backbone fusion process. Specifically, ViT patch tokens are transformed into spatial feature maps and aligned with the corresponding ConvNeXtV2-L stages in terms of spatial resolution. Each paired representation is then projected into a common channel dimension, enabling cross-architecture feature integration at multiple spatial scales. A top-down pathway progressively propagates higher-level semantic information towards finer-resolution features, producing refined multi-scale representations. Global average pooling is subsequently applied to each refined level to construct a scale-aware feature descriptor. In parallel, the original global embeddings from both encoders are retained to preserve complementary global contextual information. Finally, the multi-scale descriptors and global representations are concatenated to form a unified feature representation for classification. Through this design, CBPF integrates hierarchical spatial features, patch-level representations, and global contextual information within a single cross-backbone framework, positioning this architectural design as a new way of feature fusion of two different deep models.

The proposed CBPF framework combines the ConvNeXtV2-L feature maps
$\{\mathbf{C}_l\}_{l=3}^{5}$ with the Transformer feature maps
$\mathbf{V}_{14}$ and $\mathbf{V}_{7}$. It produces a multi-scale feature descriptor, denoted by $\mathbf{z}_{\mathrm{pyr}}$.

CBPF consists of four operations: scale alignment, lateral feature fusion, top-down aggregation, and feature refinement. The pyramid width is set to $d=256$.

\paragraph{Scale Alignment}

Each convolutional feature map is paired with a Transformer feature map of the same spatial resolution. The $14\times14$ Transformer map is upsampled to match the $28\times28$ convolutional map:

\begin{equation}
\tilde{\mathbf{V}}_l=
\begin{cases}
\mathbf{V}_{7}, & l=5,\\
\mathbf{V}_{14}, & l=4,\\
\Up_{\mathrm{bil}}(\mathbf{V}_{14}), & l=3.
\end{cases}
\label{eq:align}
\end{equation}

Here, $\Up_{\mathrm{bil}}$ denotes bilinear upsampling.

\paragraph{Lateral Feature Fusion}

At each level, the convolutional and Transformer feature maps are normalised separately. They are then concatenated along the channel dimension and projected to $d$ channels:

\begin{align}
\mathbf{X}_l
&=
\Concat\big(
\GN_1(\mathbf{C}_l),
\GN_1(\tilde{\mathbf{V}}_l)
\big),
\label{eq:concat}\\
\mathbf{L}_l
&=
\GELU\big(
\GN_{32}(
\mathbf{W}^{\mathrm{lat}}_l
\ast\mathbf{X}_l
)
\big),
\label{eq:lateral}
\end{align}

where $\ast$ denotes convolution. The $1\times1$ convolution
$\mathbf{W}^{\mathrm{lat}}_l$ projects the concatenated features to 256 channels. Its input channel dimensions are 1408, 1792, and 2560 for levels 3, 4, and 5, respectively. GELU denotes the Gaussian error linear unit~\cite{hendrycks2016gelu}.

Group normalisation~\cite{wu2018gn} is defined as

\begin{equation}
\GN_G(\mathbf{X})_c=
\gamma_c
\frac{\mathbf{X}_c-\mu_{g(c)}}
{\sqrt{\sigma^2_{g(c)}+\varepsilon}}
+\beta_c,
\label{eq:gn}
\end{equation}

where $g(c)$ identifies the group containing channel $c$. The mean and variance are calculated over the channels in each group and all spatial positions. The parameters $\gamma_c$ and $\beta_c$ are learnable. $\GN_1$ normalises each feature map using one group. $\GN_{32}$ uses 32 groups, with eight channels per group.

\paragraph{Top-Down Aggregation}

The top-down pathway transfers coarse semantic information to finer feature maps. It uses bilinear upsampling and element-wise addition:

\begin{equation}
\tilde{\mathbf{P}}_5=\mathbf{L}_5,
\end{equation}

\begin{equation}
\tilde{\mathbf{P}}_l=
\mathbf{L}_l+
\Up_{\mathrm{bil}}(
\tilde{\mathbf{P}}_{l+1}
),
\qquad l=4,3,
\label{eq:topdown}
\end{equation}

where $\Up_{\mathrm{bil}}$ denotes bilinear upsampling by a factor of two, as indicated in Fig.~\ref{fig:arch}. This operation combines features from adjacent pyramid levels.

\paragraph{Feature Refinement and Pooling}

Each aggregated feature map is refined using a $3\times3$ convolution, group normalisation, and GELU activation:

\begin{equation}
\mathbf{P}_l=
\GELU\big(
\GN_{32}(
\mathbf{W}^{\mathrm{sm}}_l
\ast\tilde{\mathbf{P}}_l
)
\big),
\label{eq:smooth}
\end{equation}

where
$\mathbf{W}^{\mathrm{sm}}_l\in
\mathbb{R}^{d\times d\times3\times3}$
is a level-specific convolution kernel. Zero padding of one pixel is used.

Each refined feature map is summarised using global average pooling and global max pooling:

\begin{equation}
\mathbf{p}_l=
\big[
\GAP(\mathbf{P}_l);
\GMP(\mathbf{P}_l)
\big]
\in\mathbb{R}^{2d},
\label{eq:pool}
\end{equation}

where

\begin{equation}
\GMP(\mathbf{X})_c=
\max_{i,j}\mathbf{X}_{c,i,j}.
\end{equation}

The three pooled descriptors are concatenated to form the pyramid descriptor:

\begin{equation}
\mathbf{z}_{\mathrm{pyr}}=
[\mathbf{p}_3;\mathbf{p}_4;\mathbf{p}_5]
\in\mathbb{R}^{6d}
=\mathbb{R}^{1536}.
\label{eq:zpyr}
\end{equation}

GAP captures the overall feature response, while GMP retains the strongest spatial response at each channel.

\paragraph{Relation to Feature Pyramid Networks}
Conventional Feature Pyramid Networks (FPN)~\cite{lin2017feature} build multi-scale representations within a single hierarchical backbone, which introduces an inherent semantic gap when merging semantically weak high-resolution maps with coarse deep features~\cite{pang2019libra, tan2020efficientdet}. Furthermore, direct top-down addition across unaligned feature distributions can cause feature inconsistency, upsampling aliasing, and the dilution of fine-grained diagnostic cues~\cite{liu2018path}. To overcome these limitations, the proposed Cross-Backbone Pyramid Fusion (CBPF) module in DermCBPF-Net pairs local hierarchical features $\{\mathbf{C}_l\}_{l=3}^{5}$ from ConvNeXtV2-L with globally contextualized patch-token maps $\tilde{\mathbf{V}}_l$ from ViT-L/16 across three spatial resolutions. By applying single-group normalisation ($\GN_1$)~\cite{wu2018gn} prior to channel concatenation and non-linear $1\times1$ lateral projections with $\GN_{32}$ and $\GELU$~\cite{hendrycks2016gelu}, CBPF aligns heterogeneous feature statistics and enriches shallow spatial levels with global self-attention context before top-down aggregation. Following bilinear top-down addition, level-specific $3\times3$ convolutional smoothing blocks mitigate spatial aliasing, while joint global average pooling ($\GAP$) and global max pooling ($\GMP$) across every refined pyramid level preserve both holistic structure and peak local activations. Finally, concatenating the resulting multi-scale descriptor $\mathbf{z}_{\mathrm{pyr}}$ with the normalised global backbone embeddings $\hat{\mathbf{g}}_C$ and $\hat{\mathbf{g}}_V$ compensates for one-way pyramid propagation and yields a unified representation for fine-grained skin lesion classification.

\subsubsection{Feature Aggregation and Classification}
\label{subsec:head}

The pyramid descriptor is combined with the global feature representations from both feature extractors. Before concatenation, the global representations are normalised:

\begin{align}
\hat{\mathbf{g}}_C&=\LN_C(\mathbf{g}_C),\\
\hat{\mathbf{g}}_V&=\LN_V(\mathbf{g}_V).
\label{eq:ghat}
\end{align}

The final feature vector is

\begin{equation}
\mathbf{z}=
[
\mathbf{z}_{\mathrm{pyr}};
\hat{\mathbf{g}}_C;
\hat{\mathbf{g}}_V
]
\in\mathbb{R}^{D_z},
\label{eq:z}
\end{equation}

where

\begin{equation}
D_z=6d+1536+D=4096.
\end{equation}

This vector is passed to a single classification head with two hidden fully connected layers:

\begin{align}
\mathbf{u}_0&=
\Drop(\LN(\mathbf{z})),
\label{eq:u0}\\
\mathbf{u}_1&=
\Drop\big(
\GELU(
\mathbf{W}_1\mathbf{u}_0+\mathbf{b}_1
)
\big),
\label{eq:u1}\\
\mathbf{u}_2&=
\Drop\big(
\GELU(
\mathbf{W}_2\mathbf{u}_1+\mathbf{b}_2
)
\big),
\label{eq:u2}\\
\mathbf{o}&=
\mathbf{W}_3\mathbf{u}_2+\mathbf{b}_3,
\label{eq:o}\\
\hat{\mathbf{y}}&=
\softmax(\mathbf{o}).
\label{eq:softmax}
\end{align}

The weight dimensions are
$\mathbf{W}_1\in\mathbb{R}^{1024\times4096}$,
$\mathbf{W}_2\in\mathbb{R}^{512\times1024}$, and
$\mathbf{W}_3\in\mathbb{R}^{K\times512}$.

The dropout operation~\cite{srivastava2014dropout} is defined as

\begin{equation}
\Drop(\mathbf{u})=
\frac{\mathbf{m}\odot\mathbf{u}}{1-p},
\end{equation}

where $m_i\sim\mathrm{Bernoulli}(1-p)$ and $p=0.3$ during training. Dropout is disabled during inference.

\begin{table*}[!t]
\centering
\caption{Layer-wise configuration of DermCBPF-Net for a $3\times224\times224$ input. Tensor sizes are channels $\times$ height $\times$ width.}
\label{tab:config}
\scriptsize
\setlength{\tabcolsep}{4pt}
\renewcommand{\arraystretch}{1.08}
\resizebox{\textwidth}{!}{%
\begin{tabular}{@{}llll@{}}
\toprule
\textbf{Stage} & \textbf{Symbol} & \textbf{Operation} & \textbf{Output size}\\
\midrule
\multicolumn{4}{@{}l}{\emph{ConvNeXtV2-L feature extraction}}\\
Stem + Stage 1 & -- & $4\times4$ conv, stride 4; 3 blocks & $192\times56\times56$\\
Stage 2 & $\mathbf{C}_3$ & Down-sampling; 3 blocks & $384\times28\times28$\\
Stage 3 & $\mathbf{C}_4$ & Down-sampling; 27 blocks & $768\times14\times14$\\
Stage 4 & $\mathbf{C}_5$ & Down-sampling; 3 blocks & $1536\times7\times7$\\
Global representation & $\mathbf{g}_C$ & GAP, LayerNorm & $1536$\\
\midrule
\multicolumn{4}{@{}l}{\emph{ViT-L/16 feature extraction}}\\
Patch embedding & -- & $16\times16$ patches, [CLS] token, position embedding & $197\times1024$\\
Encoder & $(\mathbf{h}_{\mathrm{cls}},\mathbf{T})$ & 24 layers, 16 heads & $197\times1024$\\
Map at $14\times14$ & $\mathbf{V}_{14}$ & Remove [CLS], reshape, $1\times1$ conv & $1024\times14\times14$\\
Map at $7\times7$ & $\mathbf{V}_{7}$ & $2\times2$ average pooling, $1\times1$ conv & $1024\times7\times7$\\
Global representation & $\mathbf{g}_V$ & [CLS] token, dense layer, $\tanh$ & $1024$\\
\midrule
\multicolumn{4}{@{}l}{\emph{CBPF framework}}\\
Level 5 & $\mathbf{L}_5,\mathbf{P}_5$ & GN, concatenation, $1\times1$ conv; $3\times3$ conv & $256\times7\times7$\\
Level 4 & $\mathbf{L}_4,\mathbf{P}_4$ & GN, concatenation, $1\times1$ conv; top-down addition; $3\times3$ conv & $256\times14\times14$\\
Level 3 & $\mathbf{L}_3,\mathbf{P}_3$ & GN, concatenation, $1\times1$ conv; top-down addition; $3\times3$ conv & $256\times28\times28$\\
Pyramid descriptor & $\mathbf{z}_{\mathrm{pyr}}$ & GAP and GMP at each level; concatenation & $1536$\\
\midrule
\multicolumn{4}{@{}l}{\emph{Feature aggregation and classification}}\\
Aggregated feature vector & $\mathbf{z}$ & $[\mathbf{z}_{\mathrm{pyr}};\hat{\mathbf{g}}_C;\hat{\mathbf{g}}_V]$ & $4096$\\
Hidden layer 1 & $\mathbf{u}_1$ & LayerNorm, dropout, FC, GELU, dropout & $1024$\\
Hidden layer 2 & $\mathbf{u}_2$ & FC, GELU, dropout & $512$\\
Output & $\hat{\mathbf{y}}$ & FC, softmax & $K$\\
\bottomrule
\end{tabular}%
}
\end{table*}

\begin{algorithm}[!t]
\caption{Forward pass of DermCBPF-Net}
\label{alg:forward}
\footnotesize
\begin{algorithmic}[1]
\Require Input image $\mathbf{x}$
\Ensure Class probabilities $\hat{\mathbf{y}}$

\State $(\mathbf{C}_3,\mathbf{C}_4,\mathbf{C}_5)
\gets\mathcal{E}_C(\mathbf{x})$
\State $\mathbf{g}_C\gets
\LN_0(\GAP(\mathbf{C}_5))$

\State $(\mathbf{h}_{\mathrm{cls}},\mathbf{T})
\gets\mathcal{E}_V(\mathbf{x})$%
\State $\mathbf{g}_V\gets
\tanh(\mathbf{W}_p\mathbf{h}_{\mathrm{cls}}+\mathbf{b}_p)$

\State $\mathbf{F}\gets\mathcal{R}(\mathbf{T})$
\State $\mathbf{V}_{14}\gets\phi_0(\mathbf{F})$
\State $\mathbf{V}_{7}\gets
\phi_1(\AvgPool_{2\times2}(\mathbf{F}))$

\State $\tilde{\mathbf{V}}_5\gets\mathbf{V}_7$
\State $\tilde{\mathbf{V}}_4\gets\mathbf{V}_{14}$
\State $\tilde{\mathbf{V}}_3\gets
\Up_{\mathrm{bil}}(\mathbf{V}_{14})$

\For{$l\in\{3,4,5\}$}
    \State $\mathbf{X}_l\gets
    \Concat(\GN_1(\mathbf{C}_l),
    \GN_1(\tilde{\mathbf{V}}_l))$
    \State $\mathbf{L}_l\gets
    \GELU(\GN_{32}(
    \mathbf{W}^{\mathrm{lat}}_l\ast\mathbf{X}_l))$
\EndFor

\State $\tilde{\mathbf{P}}_5\gets\mathbf{L}_5$

\For{$l=4,3$}
    \State $\tilde{\mathbf{P}}_l\gets
    \mathbf{L}_l+
    \Up_{\mathrm{bil}}(\tilde{\mathbf{P}}_{l+1})$
\EndFor

\For{$l\in\{3,4,5\}$}
    \State $\mathbf{P}_l\gets
    \GELU(\GN_{32}(
    \mathbf{W}^{\mathrm{sm}}_l\ast
    \tilde{\mathbf{P}}_l))$
    \State $\mathbf{p}_l\gets
    [\GAP(\mathbf{P}_l);\GMP(\mathbf{P}_l)]$
\EndFor

\State $\mathbf{z}_{\mathrm{pyr}}\gets
[\mathbf{p}_3;\mathbf{p}_4;\mathbf{p}_5]$
\State $\mathbf{z}\gets
[\mathbf{z}_{\mathrm{pyr}};
\LN_C(\mathbf{g}_C);
\LN_V(\mathbf{g}_V)]$

\State $\mathbf{u}_0\gets\Drop(\LN(\mathbf{z}))$
\State $\mathbf{u}_1\gets
\Drop(\GELU(\mathbf{W}_1\mathbf{u}_0+\mathbf{b}_1))$
\State $\mathbf{u}_2\gets
\Drop(\GELU(\mathbf{W}_2\mathbf{u}_1+\mathbf{b}_2))$
\State $\mathbf{o}\gets\mathbf{W}_3\mathbf{u}_2+\mathbf{b}_3$
\State $\hat{\mathbf{y}}\gets\softmax(\mathbf{o})$

\State \Return $\hat{\mathbf{y}}$
\end{algorithmic}
\end{algorithm}

\subsection{Training Objective and Optimisation}
\label{subsec:training}

The model is trained using cross-entropy loss with label smoothing~\cite{szegedy2016rethinking}:

\begin{align}
\mathcal{L}
&=
-\frac{1}{B}
\sum_{n=1}^{B}
\sum_{k=1}^{K}
q_{n,k}\log\hat{y}_{n,k},
\label{eq:loss}\\
q_{n,k}
&=
(1-\alpha)\mathbf{1}[k=y_n]
+\frac{\alpha}{K},
\label{eq:target}
\end{align}

where $B$ is the batch size, $\mathbf{1}[\cdot]$ is the indicator function, and $\alpha=0.1$.

The parameters are divided into two learning-rate groups. The feature extraction group,
$\boldsymbol{\theta}_{\mathrm{bb}}$, contains ConvNeXtV2-L, ViT-L/16, the ViT pooler, and the projections $\phi_0$ and $\phi_1$. Its learning rate is $10^{-5}$. The classification group,
$\boldsymbol{\theta}_{\mathrm{h}}$, contains CBPF, the global feature normalisation layers, and the classification head. Its learning rate is $5\times10^{-4}$.

Both groups are optimised using AdamW~\cite{loshchilov2019adamw}, with weight decay $\lambda=10^{-2}$. A linear warm-up followed by cosine decay~\cite{loshchilov2017sgdr} is applied at each iteration:

\begin{align}
\eta(s)&=\eta_{(\cdot)}m(s),
\label{eq:lr}\\
m(s)&=
\begin{cases}
\dfrac{s+1}{S_w}, & s<S_w,\\[6pt]
0.01+\dfrac{0.99}{2}
[1+\cos(\pi r_s)], & s\geq S_w,
\end{cases}
\label{eq:mult}
\end{align}

where

\begin{equation}
r_s=\frac{s-S_w}{S-S_w},
\qquad
S=E\left\lfloor\frac{N}{B}\right\rfloor.
\end{equation}

Here, $E$ is the maximum number of epochs and $S_w$ is the number of warm-up iterations, corresponding to two epochs.

Gradient clipping is applied with a maximum $\ell_2$ norm of $\tau=1$:

\begin{equation}
\mathbf{g}\leftarrow
\mathbf{g}\cdot
\min\left(
1,\frac{\tau}{\|\mathbf{g}\|_2}
\right).
\label{eq:clip}
\end{equation}

Mixed-precision training~\cite{micikevicius2018mixed} is also used. The validation set is evaluated after each epoch. The checkpoint with the highest validation accuracy is retained. If two checkpoints have the same accuracy, the one with lower validation loss is selected. Early stopping was applied if validation accuracy does not improve for 15 consecutive epochs. The selected checkpoint is then evaluated on the test set. The validation set is used for checkpoint selection and early stopping, and the 24-architecture benchmark results on this set are used to select the representative CNN, Transformer, and Mamba backbones. After this backbone-selection stage, the held-out test set is used for the state-of-the-art comparison, the comparable-parameter comparison, fusion-strategy experiments, and scaled-down model evaluation. The component-level ablation study, cross-architecture pairings, and loss-function comparison are reported on the validation set, as specified in Table~\ref{tab:component}, Table~\ref{pairwise_combinations}, and Fig.~\ref{fig:loss_accuracy}. Test-set results are not used for checkpoint selection.

\subsubsection{Inference}
\label{subsec:inference}

During inference, dropout is disabled. Each test image is processed once by the model. The predicted class is the class with the highest output probability:

\begin{equation}
\hat{c}=\arg\max_{k\in\{1,\ldots,K\}}\hat{y}_k,
\label{eq:prediction}
\end{equation}

where $\hat{\mathbf{y}}$ is the output probability vector defined in Eq.~\eqref{eq:softmax}. Although parameter count and GFLOPs are reported to characterise model size and computational demand, inference latency and throughput were not measured in this study. The reported computational figures therefore do not establish real-time performance or deployment suitability on a particular device.

\subsubsection{Implementation Details}
\label{subsec:impl}
All models evaluated in this study were initialised with ImageNet~\cite{deng2009imagenet}-pre-trained weights and fine-tuned on the same dataset using the common training configuration. The 24 candidate architectures and the twelve methods included in the state-of-the-art comparison were independently implemented and trained using the predefined training and validation splits in the data described above. All models were evaluated using the same held-out test split. The models were obtained from their respective pre-trained implementations. The proposed model was implemented using PyTorch~\cite{paszke2019pytorch}. The same hyperparameters and training settings were applied to all models to ensure a consistent comparison. All experiments were conducted in a Kaggle Jupyter Notebook environment using PyTorch and two NVIDIA T4 GPUs, each with 16 GB of memory. Five independent runs were conducted. The reported results are the mean across these runs. The training settings are summarised in Table~\ref{tab:hyper}.

\begin{table}[!t]
\caption{Training configuration for the experiments.}
\label{tab:hyper}
\centering
\footnotesize
\renewcommand{\arraystretch}{1.1}
\begin{tabular}{@{}p{1.35in}p{1.9in}@{}}
\toprule
\textbf{Setting} & \textbf{Value}\\
\midrule
Input resolution & $224\times224$\\
Optimiser & AdamW, $\lambda=10^{-2}$\\
Learning rate (feature extractors / head) & $10^{-5}$ / $5\times10^{-4}$\\
Schedule & 2-epoch warm-up, cosine decay to $0.01\times$\\
Batch size $B$ & 8\\
Maximum epochs $E$ / patience & 60 / 15\\
Label smoothing $\alpha$ & 0.1\\
Dropout rate $p$ & 0.3\\
Gradient clipping $\tau$ & 1.0\\
\bottomrule
\end{tabular}
\end{table}

Grad-CAM~\cite{selvaraju2016grad} was used to examine the spatial regions that contributed to the model's predictions. Grad-CAM visualisations were generated using the feature representations extracted from the last convolutional layer of each selected model, prior to the final classification layer. Gradients of the target class score with respect to these feature activations were used to generate the class activation maps.

\subsubsection{Evaluation Criteria}
\label{subsubsec:evaluation_criteria}

Model performance was evaluated using accuracy, macro-averaged F1-score (Macro-F1), and Matthews Correlation Coefficient (MCC). These metrics assess overall performance and class-wise classification quality.

\paragraph{Accuracy}

Accuracy measures the proportion of correctly classified test images:

\begin{equation}
\mathrm{Accuracy}=
\frac{
\sum_{i=1}^{N}\mathbb{I}(y_i=\hat{y}_i)
}{N},
\label{eq:accuracy}
\end{equation}

where $N$ is the number of test images, $y_i$ is the true label, and $\hat{y}_i$ is the predicted label. The indicator function $\mathbb{I}(\cdot)$ returns 1 for a correct prediction and 0 otherwise.

\paragraph{Macro-F1 Score}

Macro-F1 is the unweighted average of the F1-scores across all classes:

\begin{equation}
\mathrm{Macro\text{-}F1}
=
\frac{1}{K}\sum_{k=1}^{K}F1_k,
\label{eq:macro_f1}
\end{equation}

where $F1_k$ is the F1-score for class $k$:

\begin{equation}
F1_k=
2\frac{
\mathrm{Precision}_k\times\mathrm{Recall}_k
}{
\mathrm{Precision}_k+\mathrm{Recall}_k
}.
\label{eq:f1}
\end{equation}

Precision and recall are calculated as:

\begin{align}
\mathrm{Precision}_k
&=
\frac{TP_k}{TP_k+FP_k},
\label{eq:precision}\\
\mathrm{Recall}_k
&=
\frac{TP_k}{TP_k+FN_k},
\label{eq:recall}
\end{align}

where $TP_k$, $FP_k$, and $FN_k$ denote the true positives, false positives, and false negatives for class $k$, respectively.

\paragraph{Matthews Correlation Coefficient}

MCC measures the agreement between the true and predicted class labels. For multiclass classification, it is calculated as:

\begin{equation}
\mathrm{MCC}=
\frac{
c\,s-\sum_{k=1}^{K}t_kp_k
}{
\sqrt{
\left(s^2-\sum_{k=1}^{K}p_k^2\right)
\left(s^2-\sum_{k=1}^{K}t_k^2\right)
}
},
\label{eq:mcc}
\end{equation}

where $K$ is the number of classes, $c$ is the sum of the diagonal elements of the confusion matrix, and $s$ is the total number of test samples. The values $t_k$ and $p_k$ represent the number of actual and predicted samples in class $k$, respectively.

MCC ranges from $-1$ to $+1$. A value of $+1$ indicates perfect classification, 0 indicates no correlation, and $-1$ indicates complete disagreement.

\section{Results and Discussion}
\label{rnd}
This section presents the experimental results. It first reports the comparative evaluation of the baseline architectures and the selection of the representative backbones, and then compares DermCBPF-Net with state-of-the-art skin lesion classification methods and with deep models of comparable parameter size. It then evaluates alternative feature fusion strategies, cross-architecture backbone pairings and loss functions, analyses the class-wise errors with a confusion matrix, examines the Grad-CAM explanations, and finally reports a scaled-down variant of the proposed model. The component-level ablation study follows in Section~\ref{abl}.

\subsection{Selection of the Best CNN, Transformer, and Mamba Models}
To identify suitable backbone architectures for the proposed model, a comparative evaluation was conducted across three major architectural families: CNNs, vision transformers, and Mamba-based architectures. The evaluated models were compared in terms of classification accuracy, macro-averaged F1-score, MCC, number of parameters, and computational complexity (GFLOPs). The values in this table are the mean validation results over five independent runs. They are used to select the representative backbone within each architectural family. Table~\ref{base_model} summarises the experimental findings.

\begin{table*}[!t]
\centering
\caption{Twenty-four candidate architectures evaluated on the validation set for backbone selection (mean over five independent runs).}
\label{base_model}
\scriptsize
\setlength{\tabcolsep}{3.5pt}
\renewcommand{\arraystretch}{1.08}
\resizebox{\textwidth}{!}{%
\begin{tabular}{llccccc}
\hline
\textbf{Category} & \textbf{Model} &
\textbf{Parameters (M)} & \textbf{GFLOPs} &
\textbf{Accuracy (\%)} & \textbf{Macro-F1 (\%)} &
\textbf{MCC (\%)} \\
\hline
\multirow{9}{*}{CNN}
& ResNet50 & 25.50 & 4.09 & 82.74 & 81.86 & 82.75 \\
& Inception-ResNet & 55.90 & 6.65 & 80.44 & 73.96 & 79.94 \\
& EfficientNet & 66.35 & 37.75 & 84.13 & 80.42 & 84.20 \\
& Xception & 22.90 & 4.70 & 86.49 & 83.12 & 87.75 \\
& GoogLeNet & 6.90 & 1.50 & 79.67 & 74.83 & 79.55 \\
& DenseNet121 & 7.98 & 2.83 & 83.59 & 79.15 & 83.65 \\
& MobileNetV3 & 5.48 & 0.22 & 77.18 & 71.94 & 77.12 \\
& \textbf{ConvNeXtV2-L} & 196.40 & 34.40 & \textbf{88.95} & 86.02 & 89.12 \\
& VGG16 & 138.37 & 15.47 & 85.05 & 80.92 & 85.18 \\
\hline
\multirow{10}{*}{Transformer}
& \textbf{ViT-L/16} & 308.50 & 59.90 & \textbf{90.28} & 88.64 & 91.44 \\
& Swin & 87.77 & 15.43 & 87.05 & 83.62 & 87.24 \\
& CoaT & 44.07 & 9.80 & 82.08 & 77.31 & 82.19 \\
& DaViT & 87.96 & 15.50 & 78.23 & 72.84 & 78.30 \\
& DeiT III & 85.84 & 17.60 & 84.38 & 80.14 & 84.52 \\
& Next-ViT & 43.82 & 8.30 & 79.21 & 74.03 & 79.30 \\
& CaiT & 46.54 & 13.90 & 80.87 & 76.02 & 80.98 \\
& MaxViT & 118.72 & 138.50 & 83.46 & 78.91 & 84.61 \\
& MViT-v2 & 50.73 & 10.20 & 83.87 & 79.43 & 84.02 \\
& XCiT & 83.83 & 16.30 & 78.56 & 73.12 & 78.08 \\
\hline
\multirow{5}{*}{Mamba}
& MambaVision-L2 & 241.50 & 37.50 & 86.36 & 82.74 & 86.05 \\
& \textbf{VMamba} & 89 & 15.20 & \textbf{88.62} & 85.31 & 89.79 \\
& MambaTSR & 0.90 & 1.70 & 77.79 & 69.92 & 77.84 \\
& MambaML & 85.00 & 36.90 & 76.26 & 72.91 & 78.39 \\
& EfficientVMamba & 33 & 4 & 84.97 & 80.73 & 85.13 \\
\hline
\end{tabular}%
}
\end{table*}

Among the evaluated CNN architectures, ConvNeXtV2-L achieved the highest classification accuracy of 88.95\%, with a macro-F1 score of 86.02\% and an MCC of 89.12\%. Xception achieved the second-highest accuracy of 86.49\%, followed by VGG16 at 85.05\% and EfficientNet at 84.13\%. Although ConvNeXtV2-L demonstrated the strongest classification performance within the CNN category, it contains 196.40 million parameters and requires 34.40 GFLOPs. In comparison, Xception provides a relatively lightweight alternative with 22.90 million parameters and 4.70 GFLOPs, while achieving an accuracy of 86.49\%. Nevertheless, the superior classification performance of ConvNeXtV2-L makes it a suitable candidate for extracting discriminative spatial features from skin lesion images.

For the transformer-based architectures, ViT-L/16 achieved the highest classification performance, with an accuracy of 90.28\%, a macro-F1 score of 88.64\%, and an MCC of 91.44\%. This performance was higher than that of the other evaluated transformer architectures, including Swin, MViT-v2, DeiT III, and MaxViT. In particular, ViT-L/16 outperformed Swin by 3.23 percentage points in accuracy and demonstrated consistently higher macro-F1 and MCC scores. Although ViT-L/16 requires 308.50 million parameters and 59.90 GFLOPs, its comparatively strong classification performance indicates its effectiveness in capturing global relationships and long-range dependencies within skin lesion images.

Within the Mamba-based architectures, VMamba achieved the highest accuracy of 88.62\%, with a macro-F1 score of 85.31\% and an MCC of 89.79\%. It outperformed MambaVision-L2, EfficientVMamba, MambaML, and MambaTSR in all three classification metrics. VMamba requires 89 million parameters and 15.20 GFLOPs, a relatively substantial computational requirement compared with lightweight architectures. However, its superior classification results among the evaluated Mamba models make it a suitable representative of this architectural family for further investigation.

Based on these experimental findings, ConvNeXtV2-L and ViT-L/16 were selected as the principal backbones for the proposed DermCBPF-Net architecture. ConvNeXtV2-L was selected for its strong convolutional feature extraction capability, while ViT-L/16 was selected for its ability to model global contextual relationships through self-attention. VMamba, as the strongest Mamba-based architecture, serves as the Mamba representative in the cross-architecture fusion study presented in Section~\ref{sec:pairwise}.

The validation results in Table~\ref{base_model} are used only to select the representative backbones. DermCBPF-Net achieved a validation accuracy of 96.03\%, a Macro-F1 of 96.00\%, and an MCC of 95.93\%, averaged over five independent runs. The model contains 512.98 million parameters and requires 95.38 GFLOPs.

\subsection{Comparison with Recent Skin Lesion Classification Methods}
To place DermCBPF-Net in the context of recent skin lesion classification research, we compared it with twelve methods reported in the literature. Each comparison method was independently implemented and trained using the dataset and predefined training and validation splits adopted in this study. The methods were evaluated on the same test split as DermCBPF-Net, using the common training configuration summarised in Table~\ref{tab:hyper}. The values in Table~\ref{sota_models} are therefore results of our own implementations and experiments, not results copied from the original publications. Because implementation details and training conditions may differ from those in the original studies, this comparison should be interpreted as a common-protocol empirical comparison rather than a reproduction of the original papers' reported rankings. Accuracy is used as the primary metric.

To evaluate the statistical significance of accuracy differences, two-sided paired $t$-tests ($df=4$) were conducted between DermCBPF-Net and each of the twelve comparison methods using their five run-level test accuracies. The same random seeds were used across corresponding model runs to ensure paired comparisons under consistent experimental conditions. No multiple-comparison correction was applied. The resulting $p$-values were used to assess whether the observed performance differences were statistically significant across repeated training runs.

\begin{table}[htbp]
\centering
\caption{Accuracy (\%) comparison with SOTA methods on the test set (mean $\pm$ SD over five independent runs).}
\label{sota_models}
\begin{threeparttable}
\begin{tabular}{lc}
\hline
Model & Accuracy (\%) \\
\hline
DermaFusionNet (DFN)~\cite{melon2026dual} & $89.54 \pm 0.57^{**}$ \\
Attention-Guided~\cite{hanum2026attention} & $92.28 \pm 0.52^{**}$ \\
DermaMamba~\cite{yao2025dermamamba} & $88.87 \pm 0.48^{**}$ \\
SkinMamba~\cite{zhang2025skinmamba} & $91.56 \pm 0.56^{**}$ \\
Hybrid CNN-ViT~\cite{aruk2025novel} & $90.74 \pm 0.50^{**}$ \\
Deep Ensemble Model~\cite{thwin2024skin} & $87.96 \pm 0.57^{**}$ \\
Inherent Learning~\cite{hosny2024explainable} & $88.97 \pm 0.51^{**}$ \\
S-MobileNet~\cite{sulthana2024novel} & $86.26 \pm 0.48^{**}$ \\
MOAT~\cite{radhakrishnan2025moat} & $87.81 \pm 0.57^{**}$ \\
EFAM-Net~\cite{ji2024efam} & $90.02 \pm 0.56^{**}$ \\
DermViT~\cite{zhang2025dermvit} & $91.58 \pm 0.50^{**}$ \\
SKINC-NET~\cite{asif2025skinc} & $90.00 \pm 0.57^{**}$ \\
\hline
\textbf{DermCBPF-Net} & $\mathbf{95.82 \pm 0.21}$ \\
\hline
\end{tabular}
\begin{tablenotes}
\footnotesize
\item[**] Statistically significant difference compared with DermCBPF-Net (paired $t$-test, $p<0.01$).
\end{tablenotes}
\end{threeparttable}
\end{table}

As shown in Table~\ref{sota_models}, DermCBPF-Net achieved the highest classification accuracy of $95.82\% \pm 0.21$ among all evaluated methods. Among the comparison methods, Attention-Guided achieved the highest accuracy ($92.28\% \pm 0.52$), followed by DermViT ($91.58\% \pm 0.50$), SkinMamba ($91.56\% \pm 0.56$), and DermaFusionNet (DFN; $89.54\% \pm 0.57$). DermCBPF-Net therefore achieved absolute accuracy improvements of 3.54, 4.24, 4.26, and 6.28 percentage points over these four methods, respectively. Compared with the Hybrid CNN-ViT architecture ($90.74\% \pm 0.50$), the improvement was 5.08 percentage points.

The remaining methods showed a similar gap. DermaMamba, Inherent Learning, EFAM-Net, SKINC-NET, and MOAT achieved accuracies ranging from $87.81\%$ to $90.02\%$, whereas the Deep Ensemble Model and S-MobileNet obtained $87.96\%$ and $86.26\%$, respectively. These results indicate that DermCBPF-Net achieved higher accuracy than the evaluated CNN-, transformer-, Mamba-, attention-based, and ensemble-based approaches under the experimental setting considered in this study. Its standard deviation of 0.21 percentage points indicates low run-to-run variability on this test set.

The paired $t$-tests indicated statistically significant differences between DermCBPF-Net and all twelve comparison methods ($p<0.01$). This reflects the size of the mean accuracy gap relative to run-to-run training variability, showing a strong generalization capacity of the proposed model against SOTA approaches. 

\subsection{Comparison of the Models with Comparable Parameter Size}
To investigate the effect of model size on classification performance, the proposed DermCBPF-Net was compared with existing deep learning models having a comparable number of parameters. The comparative results are reported in Table~\ref{tab:param_comparison}. The results demonstrate that an increase in the number of parameters does not necessarily lead to improved classification accuracy. These results indicate that the classification performance of DermCBPF-Net is not solely dependent on the number of parameters, highlighting the contribution of its architectural design to improved performance.

\begin{table}[htbp]
\centering
\caption{Comparison of DermCBPF-Net with deep models of comparable parameter size (mean over five independent runs on the test set).}
\label{tab:param_comparison}
\resizebox{\columnwidth}{!}{%
\begin{tabular}{lclc}
\toprule
\textbf{Model} & \textbf{Parameters (M)} & \textbf{Type} & \textbf{Accuracy (\%)} \\
\midrule
AmoebaNet-B (GPipe)~\cite{real2019regularized} & 557.98 & CNN & 88.09 \\
EfficientNet-L2~\cite{tan2019efficientnet} & 480.25 & CNN & 85.98 \\
MaxViT-XL~\cite{tu2022maxvit} & 475.47 & Hybrid & 86.88 \\
ResNeXt-101 32$\times$32d~\cite{xie2017aggregated} & 468.57 & CNN & 87.44 \\
NFNet-F6~\cite{brock2021high} & 438.25 & CNN & 91.27 \\
ViTamin-XL~\cite{chen2024vitamin} & 436.48 & Vision-language & 90.73 \\
ViT SO400M/14 (SigLIP)~\cite{big_vision} & 429.40 & Transformer & 92.81 \\
ConvNeXtV2-Huge~\cite{woo2023convnext} & 658.17 & CNN & 91.21 \\
RegNetY-128GF~\cite{radosavovic2020designing} & 642.84 & CNN & 93.01 \\
\midrule
\textbf{DermCBPF-Net} & \textbf{512.98} & \textbf{Hybrid} & \textbf{95.82} \\
\bottomrule
\end{tabular}%
}
\end{table}

\subsection{Comparison with Different Feature Fusion Strategies}

To investigate the effectiveness of the proposed fusion mechanism, CBPF is compared with four alternative feature-fusion strategies: element-wise addition, feature concatenation, a conventional Feature Pyramid Network (FPN), and Multi-Head Attention Feature Fusion (MHAFF)~\cite{dulal2025mhaff}. All variants use the same ConvNeXtV2-L and ViT-L/16 backbones, including the global embeddings of both backbones, as well as the same classification head, dataset splits, and training configuration as DermCBPF-Net. The fusion operation is the only component that differs, which isolates its effect. Concatenation joins the features of the two backbones along the channel dimension, and element-wise addition sums them. The FPN variant applies a conventional feature pyramid network to the backbone feature maps, while MHAFF fuses the features of the two backbones using multi-head self-attention. In addition, a prediction-level ensemble averages the outputs of the separately trained ConvNeXtV2-L and ViT-L/16 classifiers. This comparison examines whether combining the individual backbone predictions can achieve performance comparable to intermediate feature-level integration.

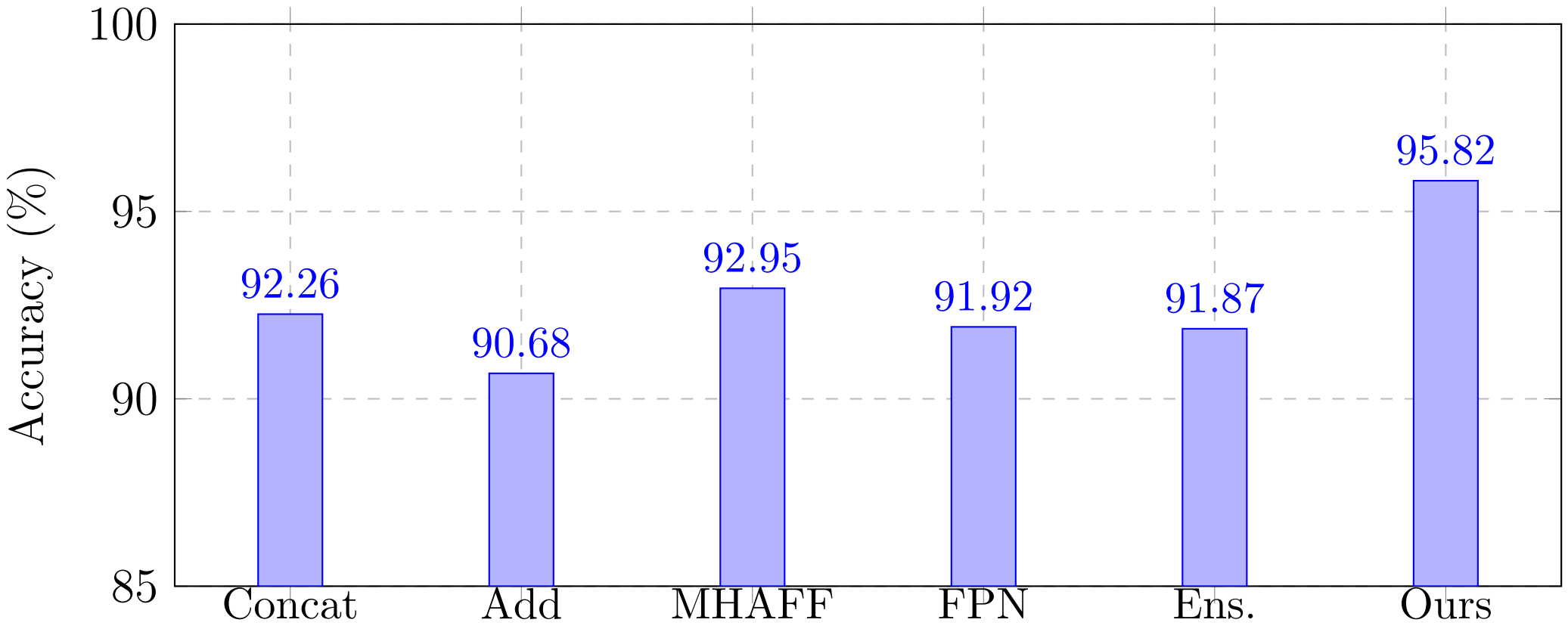
\begin{figure}[htbp]
\centering
\begin{tikzpicture}
\begin{axis}[
    ybar,
    bar width=16pt,
    width=\columnwidth,
    height=6.5cm,
    ymin=85,
    ymax=100,
    ytick={85,90,95,100},
    ylabel={Accuracy (\%)},
    symbolic x coords={Concat, Add, MHAFF, FPN, Ens., Ours},
    xtick=data,
    x tick label style={
        rotate=0,
        anchor=center,
        font=\small
    },
    nodes near coords,
    nodes near coords align={vertical},
    every node near coord/.append style={
        font=\small
    },
    enlarge x limits=0.10,
    grid=major,
    grid style={dashed},
]
\addplot coordinates {
    (Concat,92.26)
    (Add,90.68)
    (MHAFF,92.95)
    (FPN,91.92)
    (Ens.,91.87)
    (Ours,95.82)
};
\end{axis}
\end{tikzpicture}
\caption{Comparison of mean test accuracy over five independent runs across different feature fusion strategies and prediction-level ensembling. Concat: concatenation; Add: element-wise addition; Ens.: ensemble; Ours: DermCBPF-Net.}
\label{fusion_accuracy}
\end{figure}

As shown in Fig.~\ref{fusion_accuracy}, DermCBPF-Net achieves the highest mean test accuracy of 95.82\%, outperforming all alternative fusion strategies and the prediction-level ensemble. Among the alternative feature-fusion methods, MHAFF achieves the highest accuracy of 92.95\%, followed by feature concatenation at 92.26\%, FPN at 91.92\%, and element-wise addition at 90.68\%. Despite incorporating attention-based feature integration, MHAFF remains 2.87 percentage points below DermCBPF-Net. This indicates that applying multi-head attention to integrate the two backbone representations does not, by itself, achieve the same classification performance as the proposed structured fusion approach. Similarly, the lower performance of concatenation and addition suggests that directly combining the feature representations may be insufficient to fully exploit their complementary information.

The prediction-level ensemble achieves an accuracy of 91.87\%, placing it between FPN and element-wise addition. Although combining the independently trained backbone predictions provides a straightforward way to exploit their individual outputs, its performance remains 3.95 percentage points below DermCBPF-Net. This difference highlights the potential benefit of integrating complementary representations within the network rather than combining only the final classification outputs. Unlike prediction-level ensembling, CBPF enables the two backbones to interact through intermediate feature representations before the final classification.

The superior performance of DermCBPF-Net is consistent with its structured cross-backbone and hierarchical feature integration design. First, CBPF aligns and fuses the ConvNeXtV2-L feature maps and ViT-L/16 patch-token representations at three spatial resolutions (28$\times$28, 14$\times$14, and 7$\times$7). Second, its top-down aggregation pathway propagates high-level semantic information from coarser feature maps to finer resolutions. Third, the use of both global average pooling and global max pooling captures complementary information from each pyramid level, while the inclusion of the global embeddings from both backbones preserves their original representations. The component-level ablation study in Section~\ref{abl} further examines the contribution of these design elements.

\subsection{Cross-Architecture Feature Fusion Results}
\label{sec:pairwise}
To investigate the effectiveness of cross-architecture feature fusion, three pairwise combinations of the representative models from the CNN, Transformer, and Mamba categories are considered. As reported in Table~\ref{base_model}, ConvNeXtV2-L and ViT-L/16 are the best-performing models in the CNN and Transformer categories, and VMamba is the best-performing Mamba model; VMamba therefore serves as the Mamba representative. Accordingly, all possible pairwise combinations of these three architectures are evaluated, each integrated with the proposed CBPF module and trained under the identical training configuration, to identify which combination provides the most effective complementary feature representations for skin lesion classification. Table~\ref{pairwise_combinations} summarises the three unique combinations and reports the mean validation accuracy achieved by each combination over five independent runs. The ViT-L/16 + ConvNeXtV2-L combination achieved the highest accuracy, outperforming ViT-L/16 + VMamba and ConvNeXtV2-L + VMamba by 1.57 and 2.21 percentage points, respectively. These results demonstrate the effectiveness of combining CNN and transformer-based feature representations for improving skin disease classification performance.

\begin{table}[htbp]
\centering
\caption{Pairwise combinations of the representative CNN, Transformer,
and Mamba architectures for skin lesion classification (mean over five independent runs on the validation set).}
\label{pairwise_combinations}
\small
\renewcommand{\arraystretch}{1.2}
\begin{tabular}{lc}
\hline
\textbf{Combination} & \textbf{Accuracy (\%)} \\
\hline
ViT-L/16 and VMamba  & 94.46 \\
ConvNeXtV2-L and VMamba  & 93.82 \\ \hline
\textbf{ViT-L/16} and \textbf{ConvNeXtV2-L} & \textbf{96.03} \\
\hline
\end{tabular}
\end{table}

\subsection{Comparison of Different Loss Functions}
\begin{figure}[htbp]
\centering
\begin{tikzpicture}
\begin{axis}[
    ybar,
    bar width=18pt,
    width=0.85\linewidth,
    height=7cm,
    ymin=85,
    ymax=100,
    ytick={85,90,95,100},
    ylabel={Accuracy (\%)},
    xlabel={Loss Function},
    symbolic x coords={CE,WCE,FL,CB,LDAM,SC},
    xtick=data,
    nodes near coords,
    nodes near coords align={vertical},
    every node near coord/.append style={
        font=\small,
        /pgf/number format/fixed,
        /pgf/number format/precision=2
    },
    enlarge x limits=0.12,
    ylabel style={font=\small},
    xlabel style={font=\small},
    xticklabel style={font=\small},
    yticklabel style={font=\small},
    grid=major,
    grid style={dashed,gray!30},
    axis line style={black!60},
    tick style={black!60},
    title style={font=\small},
]
\addplot[
    fill=blue!55,
    draw=blue!70!black,
] coordinates {
    (CE,96.03)
    (WCE,93.47)
    (FL,91.84)
    (CB,93.25)
    (LDAM,91.57)
    (SC,90.89)
};
\end{axis}
\end{tikzpicture}
\caption{Comparison of classification accuracy obtained using
different loss functions (mean over five independent runs on the validation set).}
\label{fig:loss_accuracy}
\end{figure}
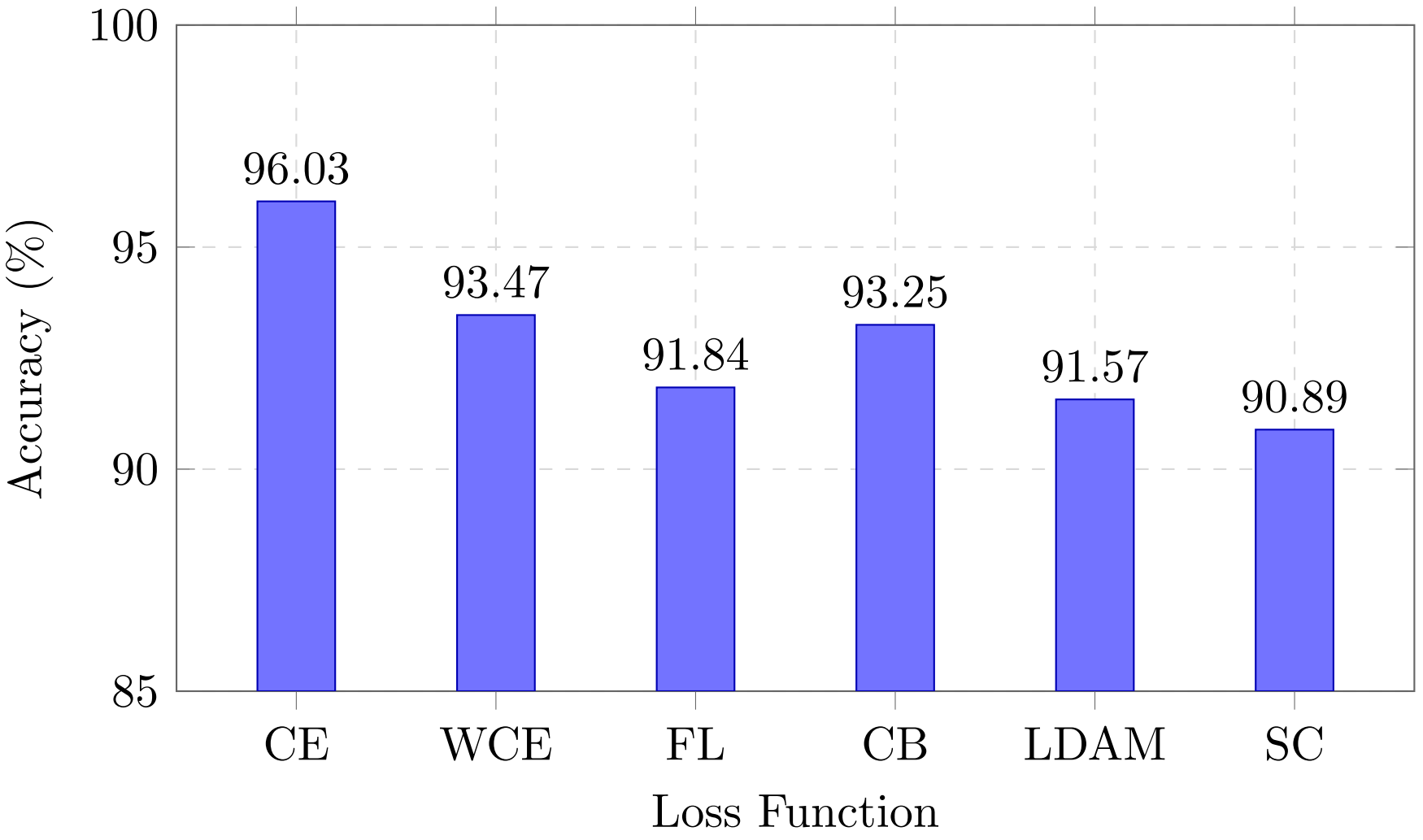

Existing research in skin lesion classification has utilised different loss functions, including cross-entropy (CE)~\cite{goodfellow2016deep}, weighted cross-entropy (WCE), focal loss (FL)~\cite{lin2017focal}, and class-balanced (CB) loss~\cite{cui2019classbalanced}. Other approaches include label-distribution-aware margin (LDAM) loss~\cite{cao2019ldam} and supervised contrastive (SC) loss~\cite{khosla2020supervised}. Among these, CE is the most commonly used objective~\cite{skin_transformer_focal}. Fig.~\ref{fig:loss_accuracy} compares these loss functions using the proposed model. CE achieves the highest accuracy of 96.03\%, outperforming WCE (93.47\%), FL (91.84\%), CB (93.25\%), LDAM (91.57\%), and SC loss (90.89\%). This outcome is consistent with the design of these objectives: WCE, CB, and LDAM are primarily intended to mitigate class imbalance, whereas the dataset considered in this study is class-balanced, so they offer no advantage over plain CE in this setting.

\subsection{Confusion Matrix Analysis}
\begin{figure*}[htbp]
    \centering
    \includegraphics[width=\textwidth]
    {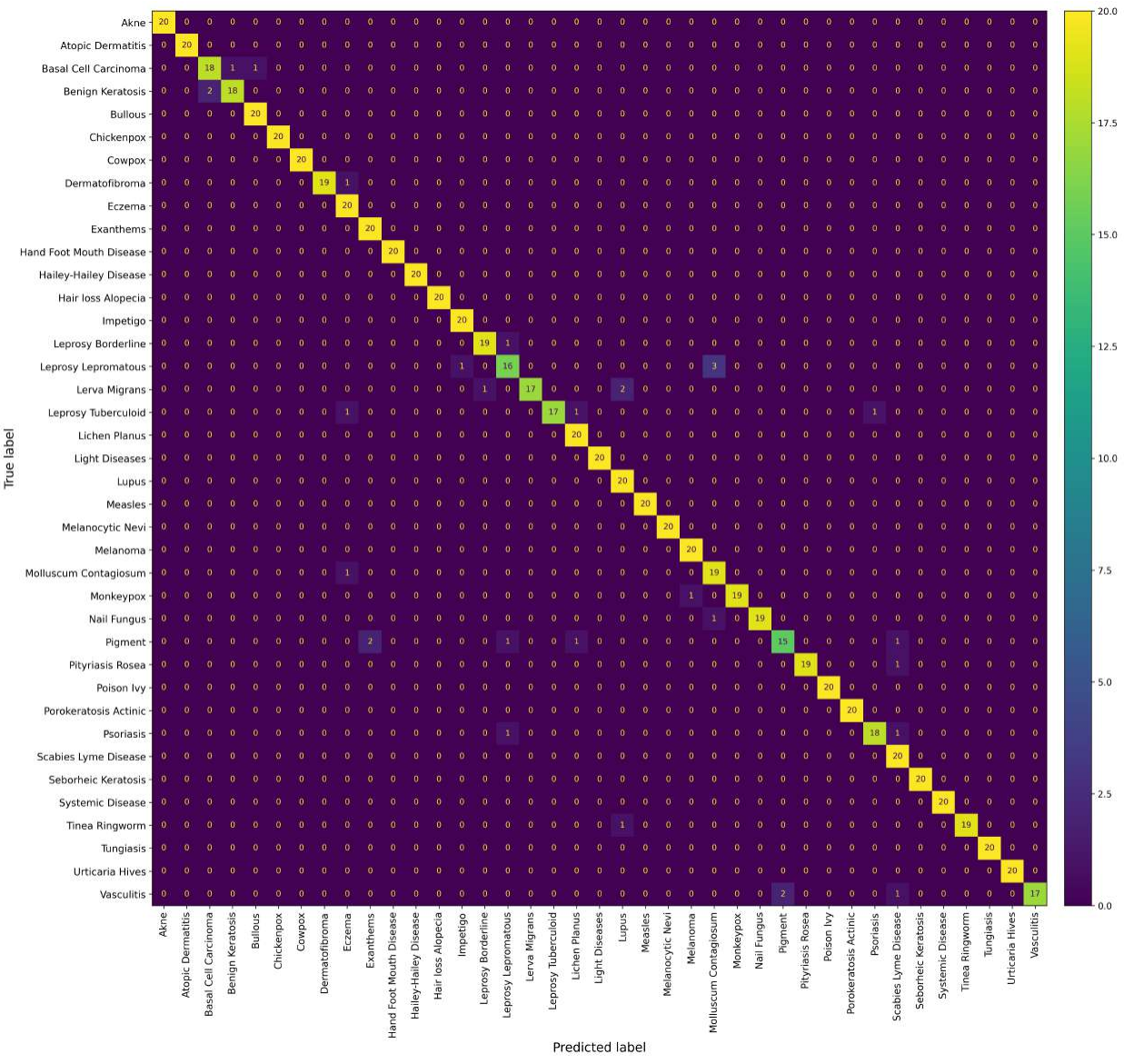}
    \caption{Confusion matrix from the five-run experiment, showing the run selected for visualisation because it had the highest test accuracy (749 of 780 test images correct, 96.03\%).}
    \label{fig:confusion_matrix}
\end{figure*}

The confusion matrix in Fig.~\ref{fig:confusion_matrix} provides a class-wise view of the proposed model across all 39 skin disease classes, comparing the actual class labels with the predicted labels. For this visualisation, we selected the run with the highest test accuracy among the five runs. That run classified 749 of the 780 test images correctly (96.03\%), compared with the five-run mean test accuracy of 95.82\%. Most predictions are concentrated along the main diagonal, and several classes were classified perfectly, with all 20 images correctly predicted.

Some classes showed comparatively lower performance. Pigment achieved 15 correct predictions out of 20 images, while Leprosy Lepromatous achieved 16 correct predictions. Leprosy Tuberculoid, Lerva Migrans, and Vasculitis each achieved 17 correct predictions. Several of the confusions occur between classes that share lesion appearance, colour, or texture, which is a plausible explanation. Overall, the confusion matrix shows strong classification performance on this dataset while highlighting specific classes that may require further improvement.

\subsection{Qualitative Analysis with Grad-CAM}
\begin{figure*}[!t]
\centering
\footnotesize
\setlength{\tabcolsep}{1.5pt}
\renewcommand{\arraystretch}{1.0}

\newcommand{\gc}[1]{\includegraphics[width=2.2cm,height=2.2cm]{images/#1}}
\newcolumntype{L}{>{\centering\arraybackslash}m{0.5cm}}
\newcolumntype{I}{>{\centering\arraybackslash}m{2.2cm}}

\begin{tabular}{L I I I I I I}
 & {\scriptsize Original} & {\scriptsize Hybrid CNN-ViT} & {\scriptsize SkinMamba} & {\scriptsize DermViT} & {\scriptsize Attention-Guided} & {\scriptsize DermCBPF-Net} \\[2pt]

\rotatebox{90}{Chickenpox} & \gc{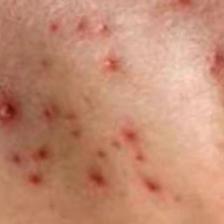} & \gc{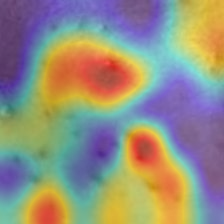} & \gc{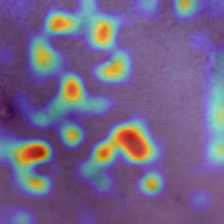} & \gc{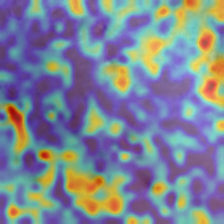} & \gc{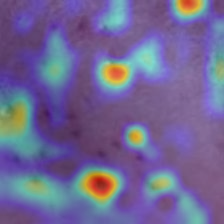} & \gc{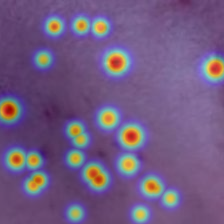} \\

\rotatebox{90}{Cowpox} & \gc{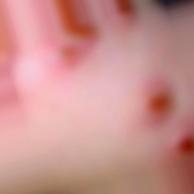} & \gc{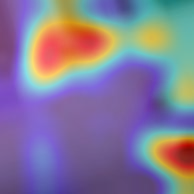} & \gc{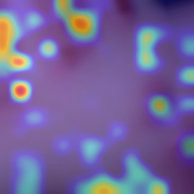} & \gc{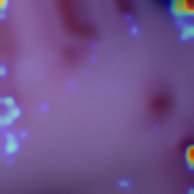} & \gc{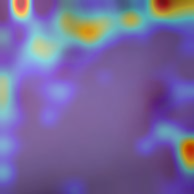} & \gc{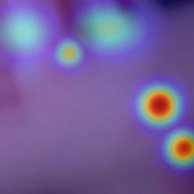} \\

\rotatebox{90}{Measles} & \gc{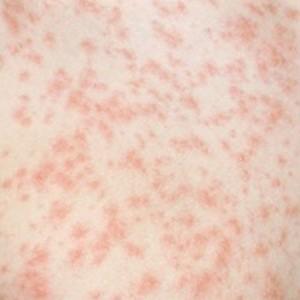} & \gc{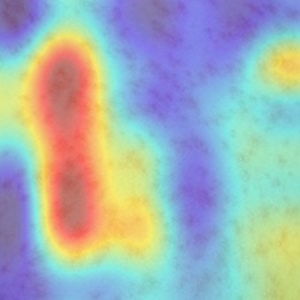} & \gc{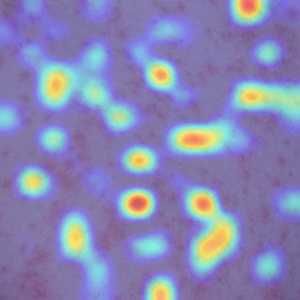} & \gc{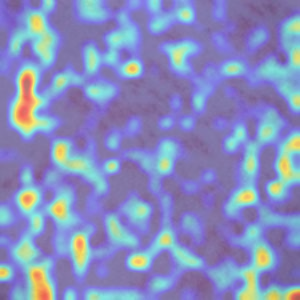} & \gc{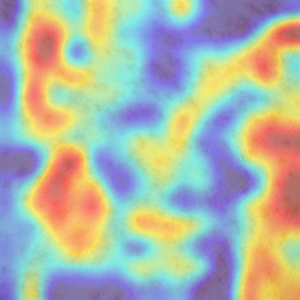} & \gc{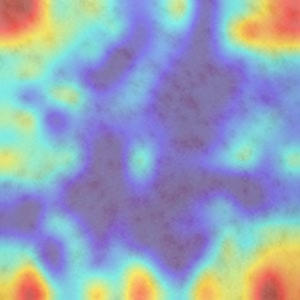} \\

\rotatebox{90}{Monkeypox} & \gc{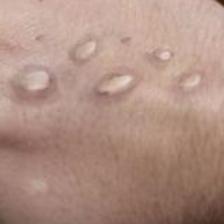} & \gc{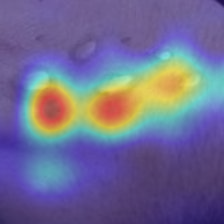} & \gc{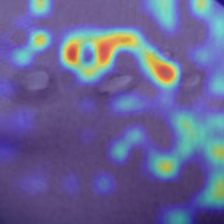} & \gc{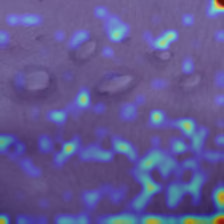} & \gc{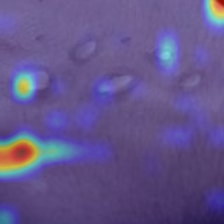} & \gc{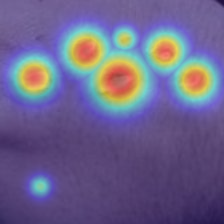} \\

\rotatebox{90}{Tungiasis} & \gc{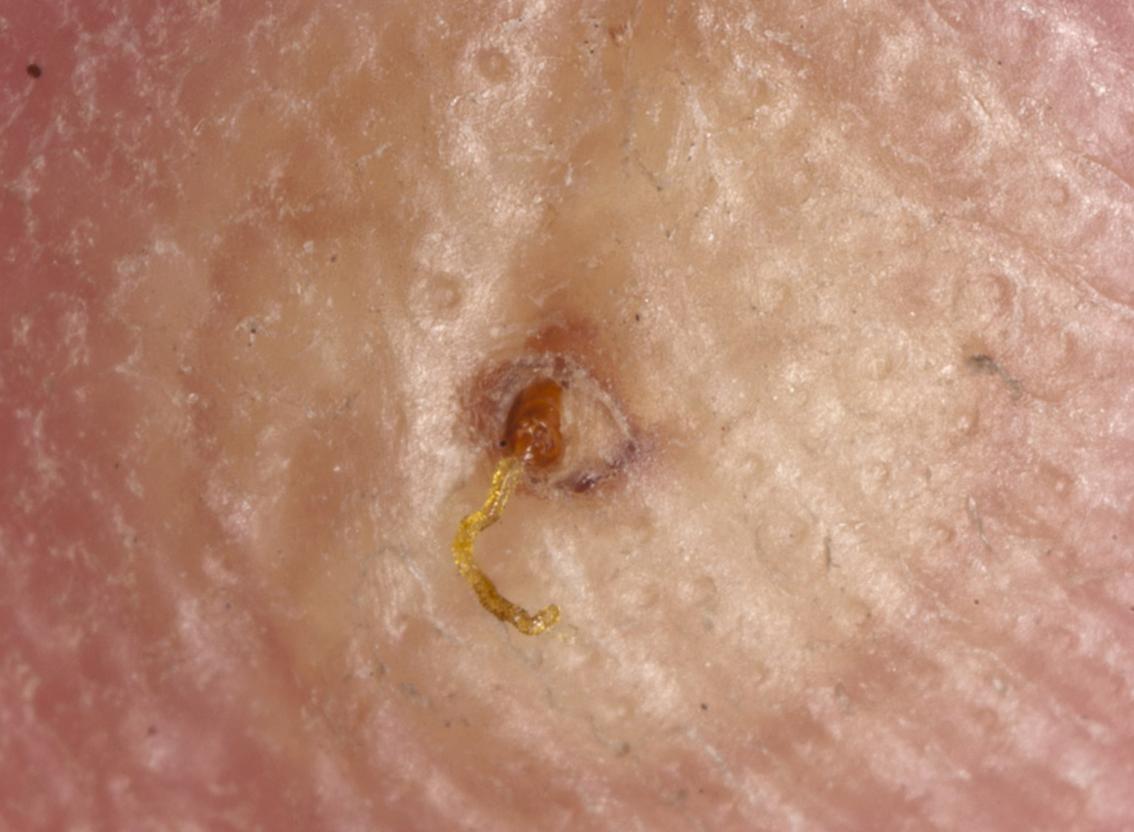} & \gc{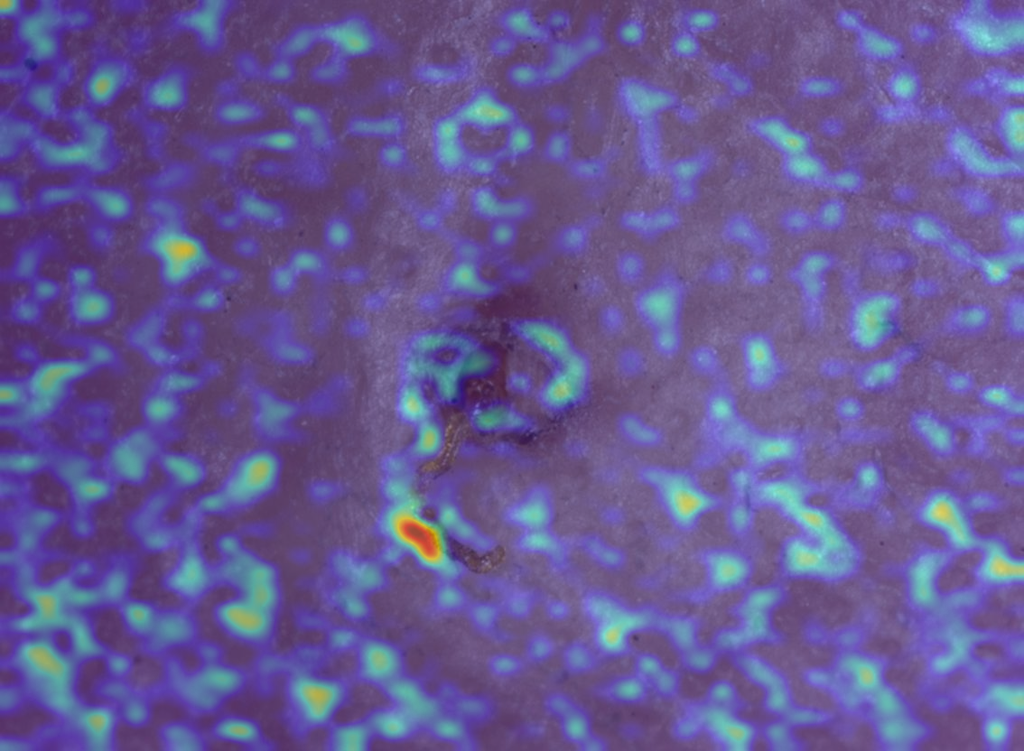} & \gc{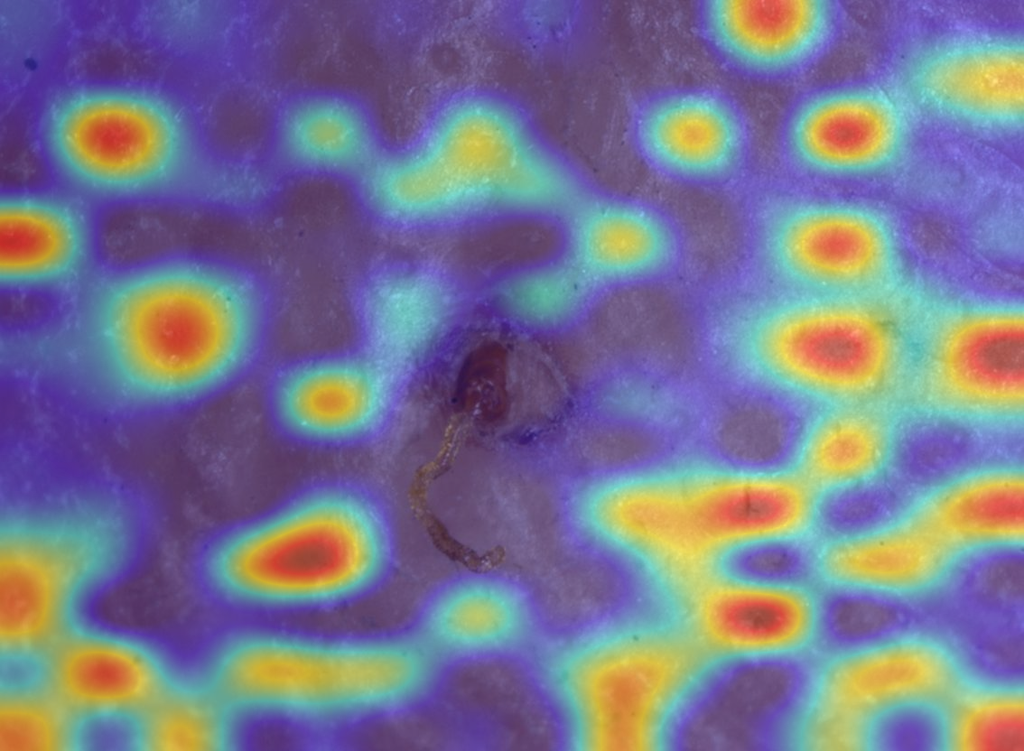} & \gc{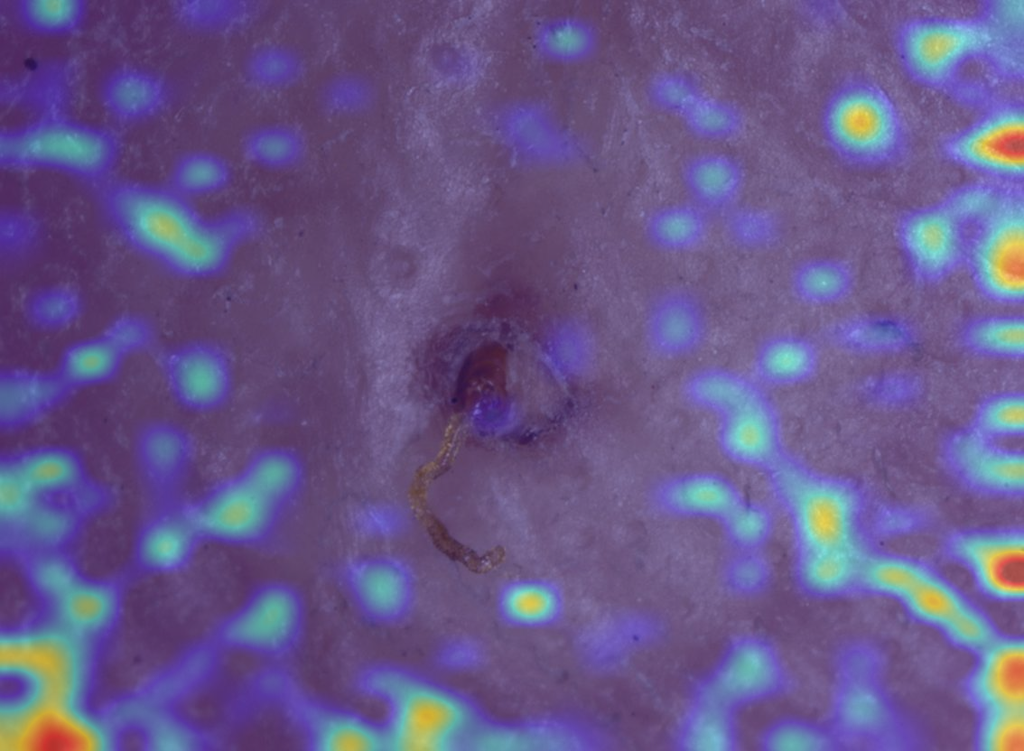} & \gc{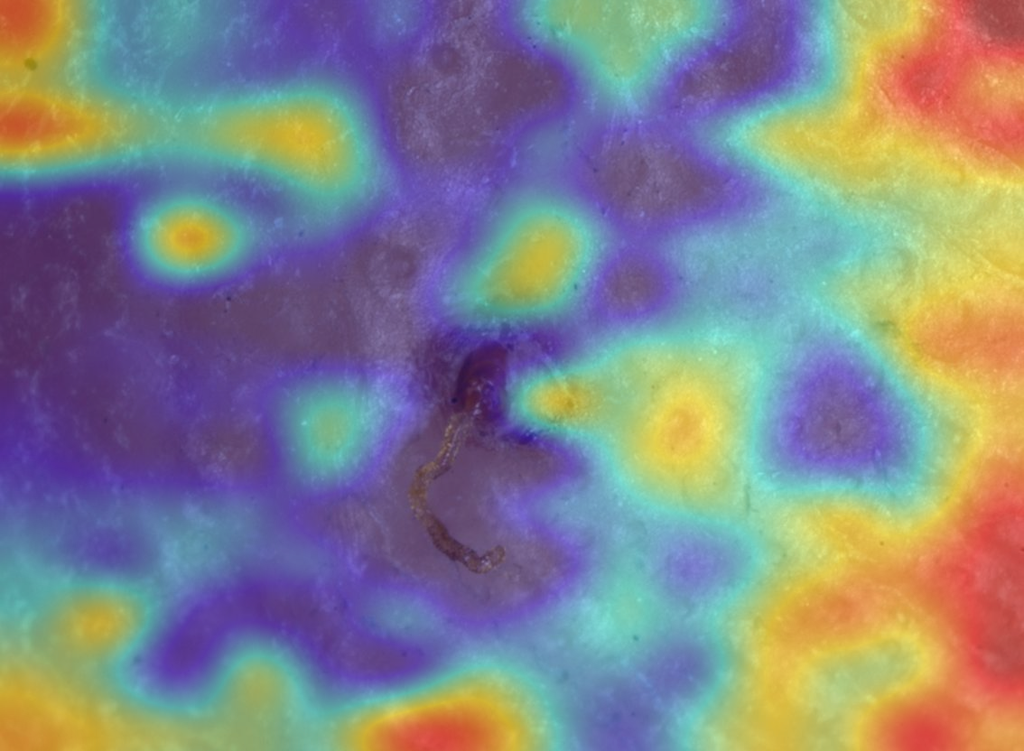} & \gc{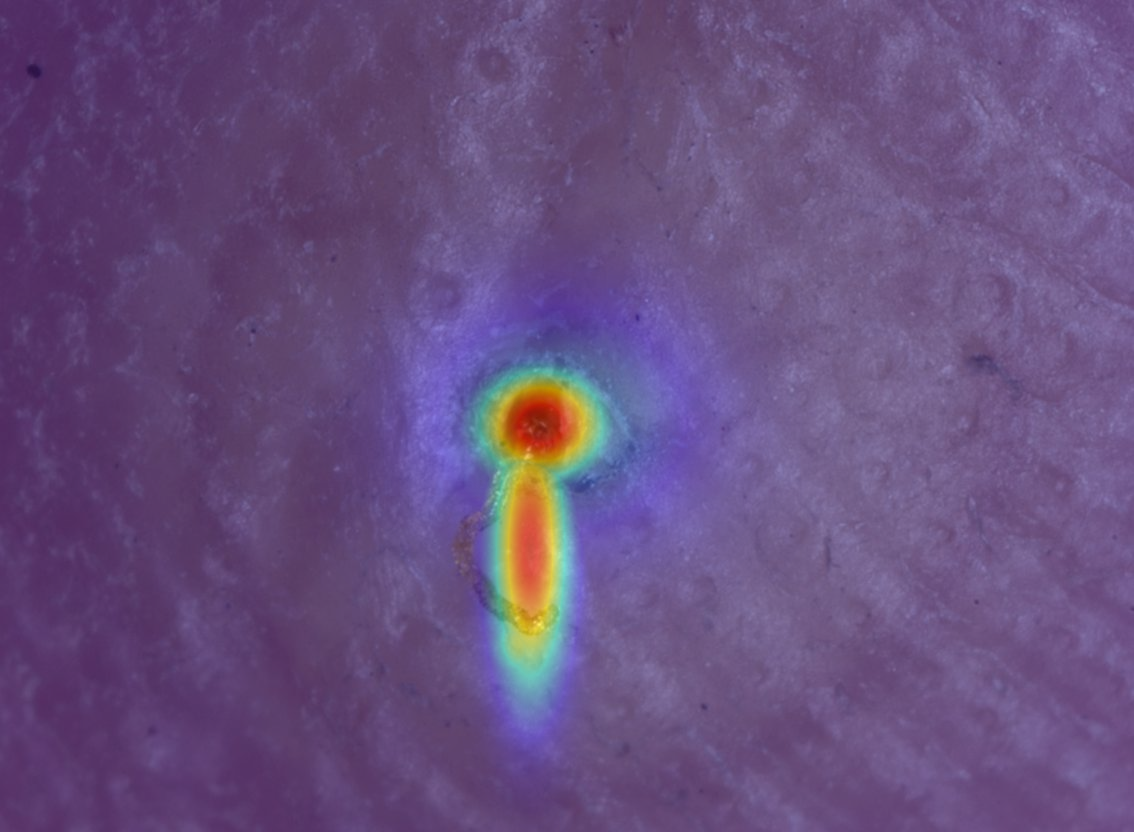} \\
\end{tabular}

\caption{Illustrative Grad-CAM visualisations from five skin disease categories.}
\label{gradcam}
\end{figure*}

To complement the quantitative evaluation, Grad-CAM was employed to investigate the spatial regions contributing to the predictions of the five highest-performing models in Table~\ref{sota_models}: DermCBPF-Net, Attention-Guided, DermViT, SkinMamba, and Hybrid CNN-ViT. Figure~\ref{gradcam} presents illustrative sample visualisations alongside the corresponding original test images for five skin disease categories: Chickenpox, Cowpox, Measles, Monkeypox, and Tungiasis. These examples are drawn from the selected highest-performing run and are intended as qualitative illustrations rather than a systematic evaluation of explanation quality across all classes or runs.

DermCBPF-Net exhibits relatively concentrated and localised activation patterns around the visually relevant regions of the skin lesions across the illustrated samples, whereas the other approaches show more diffuse or scattered activations. This suggests that the proposed architecture can focus on discriminative lesion characteristics during classification, which is consistent with its higher quantitative performance in Table~\ref{sota_models}.

\subsection{Scaled-Down Variant of the Proposed Model}
\label{sec:scaled}
The full DermCBPF-Net combines two large backbones to capture complementary visual information: ConvNeXtV2-L extracts hierarchical local patterns and fine-grained spatial features, whereas ViT-L/16 models global relationships across image regions. However, the computational requirements of these backbones may limit the practicality of the architecture in resource-constrained settings. Therefore, an additional experiment was conducted to investigate whether the proposed fusion design could preserve its classification capability when using substantially smaller feature extractors. Specifically, ConvNeXtV2-L and ViT-L/16 were replaced with ConvNeXtV2-Atto and ViT-Base, keeping the other components same, and we call it tiny DermCBPF-Net. This experiment also provides a strong foundation to implement the proposed model in the hand-held, light devices for practical application. 

As shown in Table~\ref{tab:reduced_model_comparison}, the individual backbones provide relatively limited classification performance compared with their fused configuration. The reduced DermCBPF-Net achieves 92.97\% validation accuracy and 92.58\% test accuracy, indicating that the combination of the two smaller feature extractors provides a more effective representation than either backbone alone. This improvement is consistent with the rationale of the proposed architecture: local feature extraction and global contextual modelling offer complementary information that can benefit skin lesion recognition when integrated through the fusion framework. Importantly, the reduced configuration retains a test accuracy only 3.24 percentage points below the full model, despite using approximately 19\% of its parameters and GFLOPs. Its test accuracy also exceeds that of the strongest of the twelve compared methods (Attention-Guided, 92.28\%; Table~\ref{sota_models}). These findings suggest that the proposed design does not depend exclusively on the capacity of the large backbones to achieve competitive classification performance and that a substantial proportion of its predictive performance can be retained with considerably lower computational requirements. Nevertheless, the individual-backbone comparison does not isolate the contribution of the fusion module from the combined effects of feature extraction and fusion. Furthermore, although the reduction in parameters and GFLOPs indicates lower computational complexity, inference latency and memory consumption were not measured. Therefore, the reduced configuration should be interpreted as a lower-compute alternative rather than a demonstrated deployment-ready model.

\begin{table}[t]
\centering
\caption{Performance and complexity of the full and reduced models.}
\label{tab:reduced_model_comparison}
\footnotesize
\setlength{\tabcolsep}{3pt}
\renewcommand{\arraystretch}{1.15}
\begin{tabular}{lcccc}
\hline
\textbf{Model} &
\textbf{Val.} &
\textbf{Test} &
\textbf{Params.} &
\textbf{GFLOPs} \\
&
\textbf{Acc. (\%)} &
\textbf{Acc. (\%)} &
\textbf{(M)} &
\\
\hline
ConvNeXtV2-Atto & 84.97 & 81.28 & 3.387 & 0.552 \\
ViT-Base & 87.69 & 85.51 & 86.389 & 16.867 \\
Tiny DermCBPF-Net & 92.97 & 92.58 & 97.891 & 18.410 \\
DermCBPF-Net & 96.03 & 95.82 & 512.980 & 95.380 \\
\hline
\end{tabular}
\end{table}

\section{Ablation Study}
\label{abl}

To evaluate the contributions of the major components of the proposed Cross-Backbone Pyramid Fusion (CBPF) module, we conducted controlled ablation experiments covering backbone selection, global embeddings, multi-scale features, cross-backbone fusion, and feature aggregation. All experiments follow the same training protocol and data splits, with accuracy reported as the mean over five independent runs. The results are summarised in Table~\ref{tab:component}.

\subsection{Backbone Complementarity and Architectural Diversity}

ConvNeXtV2-L and ViT-L/16 achieve accuracies of 88.95\% and 90.28\%, respectively. Combining their global embeddings without the spatial pyramid improves accuracy to 92.31\%, suggesting that the two backbones provide complementary representations. Under the CBPF architecture, homogeneous ConvNeXtV2-L and ViT-L/16 pairings achieve 93.94\% and 93.57\%, respectively. In comparison, the heterogeneous configuration achieves 96.03\%, outperforming the homogeneous configurations by 2.09 and 2.46 percentage points, respectively. This result supports the use of complementary convolutional and Transformer-based backbones.

\subsection{Contribution of Global Backbone Embeddings}

Removing the ConvNeXtV2-L global embedding reduces accuracy to 94.82\%, while removing the ViT-L/16 global embedding reduces it to 94.40\%. Removing both embeddings results in a further reduction to 91.84\%. These results indicate that both global representations contribute to the final performance, with the ViT-L/16 embedding showing a larger individual contribution in the evaluated configuration.

\subsection{Contribution of Multi-scale Spatial Representations}

Using P3, P4, and P5 independently achieves accuracies of 92.09\%, 92.55\%, and 92.64\%, respectively. Combining P3 and P5 improves the reported mean accuracy to 94.54\%, while the complete CBPF architecture, which incorporates all three pyramid levels and the remaining components, achieves 96.03\%. These mean values are consistent with a benefit from combining spatial resolutions in the tested configurations.

\subsection{Effect of the Cross-Backbone Fusion Mechanism}

Removing the top-down pathway reduces accuracy to 94.28\%, representing a decrease of 1.75 percentage points compared with the complete architecture. Replacing lateral concatenation with element-wise addition achieves 94.59\%, a reduction of 1.44 percentage points. The reported means are consistent with a contribution from both top-down information propagation and the selected concatenation-based fusion operation. 

\subsection{Effect of Feature Aggregation and Refinement}

Removing the smoothing convolutions reduces accuracy to 95.07\%, corresponding to a decrease of 0.96 percentage points. For the pooling strategy, average pooling alone achieves 94.90\%, while maximum pooling alone achieves 95.01\%. Both are lower than the 96.03\% achieved by the complete dual-pooling configuration. The reported means are consistent with a benefit from smoothing convolutions and from combining average and maximum pooling in this configuration.

\begin{table*}[!t]
\caption{Ablation study of the major architectural components of the proposed CBPF module. Accuracy is reported as the mean over five independent runs (\%) on validation data.}
\label{tab:component}
\centering
\footnotesize
\setlength{\tabcolsep}{7pt}
\renewcommand{\arraystretch}{1.12}
\begin{tabular}{llc}
\toprule
\textbf{Component} & \textbf{Configuration} & \textbf{Accuracy (\%)} \\
\midrule

\multicolumn{3}{l}{\textit{Backbone complementarity and architectural diversity}} \\
& ConvNeXtV2-L alone & 88.95 \\
& ViT-L/16 alone & 90.28 \\
& Both global embeddings without pyramid & 92.31 \\
& ConvNeXtV2-L + ConvNeXtV2-L under CBPF & 93.94 \\
& ViT-L/16 + ViT-L/16 under CBPF & 93.57 \\

\midrule
\multicolumn{3}{l}{\textit{Global backbone embeddings}} \\
& Without ConvNeXtV2-L global embedding & 94.82 \\
& Without ViT-L/16 global embedding & 94.40 \\
& Without both global embeddings & 91.84 \\

\midrule
\multicolumn{3}{l}{\textit{Multi-scale spatial representations}} \\
& P3 only & 92.09 \\
& P4 only & 92.55 \\
& P5 only & 92.64 \\
& P3 + P5 & 94.54 \\

\midrule
\multicolumn{3}{l}{\textit{Cross-backbone fusion}} \\
& Without top-down pathway & 94.28 \\
& Lateral addition instead of concatenation & 94.59 \\

\midrule
\multicolumn{3}{l}{\textit{Feature aggregation and refinement}} \\
& Without smoothing convolutions & 95.07 \\
& Average pooling only & 94.90 \\
& Maximum pooling only & 95.01 \\

\midrule
\textbf{Proposed architecture} & \textbf{Full CBPF} & \textbf{96.03} \\

\bottomrule
\end{tabular}
\end{table*}

\section{Conclusion}
\label{conclusion}

This study introduced DermCBPF-Net, a dual-backbone architecture for 39-class skin lesion classification, and investigated a specific cross-backbone feature-integration design through the Cross-Backbone Pyramid Fusion (CBPF) module. CBPF aligns ConvNeXtV2-L hierarchical feature maps with spatially reshaped ViT-L/16 patch-token representations at three resolutions. At each level, the paired representations are normalised, concatenated, and projected to a common channel width. A top-down pathway integrates information across resolutions, and each refined level is summarised using global average and maximum pooling. The resulting pyramid descriptor is combined with the original global embeddings of both backbones. The design adopts the established lateral and top-down organisation of feature pyramid networks; the methodological contribution is its specific application to heterogeneous CNN and Transformer representations, together with the controlled evaluation of its integration choices.

Across five independent runs, DermCBPF-Net achieved a mean test accuracy of 95.82\%, exceeding the strongest of the twelve independently implemented comparison methods by 3.54 percentage points under the common experimental protocol. With the selected backbones and classification head retained, CBPF exceeded addition, concatenation, MHAFF, and FPN fusion by 2.87 to 5.14 percentage points, and prediction-level ensembling by 3.95 percentage points. The cross-architecture experiments further showed that the ConvNeXtV2-L and ViT-L/16 pairing achieved higher accuracy than the pairings involving VMamba. Validation-set ablations provide descriptive evidence concerning the roles of the top-down pathway, lateral fusion, smoothing, pooling, pyramid levels, and global backbone embeddings. A reduced-scale configuration achieved 92.58\% test accuracy with 97.891 million parameters and 18.41 GFLOPs, approximately 19\% of the full model's parameter count and computational cost.

The findings support the effectiveness of the evaluated CBPF configuration. Future work should examine patient-level partitioning, evaluate the method on independently collected datasets, and measure inference efficiency on specified hardware. These additional evaluations are necessary for the clinical generalisation or deployment in the real-world applications.

\bibliographystyle{elsarticle-num}
\bibliography{cas-refs}

\end{document}